\documentclass[11pt,a4paper]{article}

\usepackage[T1]{fontenc}
\usepackage[utf8]{inputenc}
\usepackage{mathpazo}
\usepackage[margin=0.92in, top=0.98in, bottom=0.98in]{geometry}
\usepackage[expansion=false]{microtype}
\usepackage{amsmath,amssymb,amsthm}
\usepackage{booktabs,multirow,array,tabularx}
\usepackage{graphicx}
\usepackage[dvipsnames,table]{xcolor}
\usepackage{tikz}
\usetikzlibrary{arrows.meta,positioning,shapes.geometric,shapes.symbols,fit,calc}
\usepackage{pgfplots}
\usepgfplotslibrary{groupplots}
\pgfplotsset{compat=1.18}
\usepackage{algorithm}
\usepackage{algpseudocode}
\usepackage{enumitem}
\usepackage{natbib}
\usepackage{titlesec}
\usepackage{fancyhdr}
\usepackage{caption}
\usepackage{hyperref}

\definecolor{crimson}{HTML}{2E6F62}
\definecolor{indigo}{HTML}{A6884A}
\definecolor{ochre}{HTML}{C9AE6D}
\definecolor{forest}{HTML}{5BA897}
\definecolor{slate}{HTML}{666E6B}
\definecolor{tintbg}{HTML}{F7FAF9}

\hypersetup{
    colorlinks=true,
    linkcolor=crimson,
    citecolor=indigo,
    urlcolor=crimson,
    pdftitle={SciLineage: A Structural Survey-for-Survey System for Timing Audit, White-Space Prediction, and Living Domain Genealogies},
    pdfauthor={SciLineage Research Authors}
}

\titleformat{\section}
    {\normalfont\Large\bfseries\color{crimson}}
    {\thesection}{0.6em}{}
    [\vspace{-4pt}\color{crimson!30}\titlerule]
\titleformat{\subsection}
    {\normalfont\large\bfseries\color{black!88}}
    {\thesubsection}{0.55em}{}
\titleformat{\subsubsection}
    {\normalfont\normalsize\bfseries\itshape\color{slate}}
    {\thesubsubsection}{0.5em}{}

\renewcommand{\headrulewidth}{0.4pt}
\renewcommand{\headrule}{\hbox to\headwidth{\color{crimson!40}\leaders\hrule height \headrulewidth\hfill}}
\newtheorem{proposition}{Proposition}

\setlist[itemize]{leftmargin=1.3em, itemsep=2.5pt, topsep=3pt}
\setlist[enumerate]{leftmargin=1.4em, itemsep=2.5pt, topsep=3pt}

\newcommand{\sys}{\textsc{SciLineage}}
\newcommand{\bif}{local bifurcation}
\newcommand{\rlift}{retroactive lifting}
\newcommand{\tes}{\ensuremath{\mathrm{TES}}}
\newcommand{\bsr}{\ensuremath{\mathrm{BSR}}}
\newcommand{\isc}{\ensuremath{\mathrm{ISC}}}
\newcommand{\ins}{\ensuremath{\mathrm{INS}}}
\newcommand{\pgr}{\ensuremath{\mathrm{PGR}}}

\begin{document}

\thispagestyle{plain}
\vspace*{-14pt}
\noindent
\begin{tikzpicture}
    \node[anchor=north west, inner sep=0pt, text width=0.96\textwidth] (titlebox) at (0.32cm, 0) {
        {\footnotesize\sffamily\bfseries\color{crimson} TECHNICAL REPORT \quad $\cdot$ \quad SCIENTIFIC LITERATURE SYNTHESIS \& SCIENCE OF SCIENCE}\\[3pt]
        {\LARGE\bfseries\raggedright \sys{}, a Structural Framework for Survey Timing Audit, White Space Prediction, and Living Domain Genealogies\par}\vspace{6pt}
        {\normalsize \textbf{Haoyang Su}}\\[2pt]
        {\small\color{slate} Frontier Discovery, Survey Lifecycle Auditing, and Living Domain Genealogies}
    };
    \draw[crimson, line width=3.2pt] (0, -0.05) -- (0, -2.55);
\end{tikzpicture}

\vspace{5pt}

\noindent\textbf{\color{crimson}Abstract.}\quad
Research in artificial intelligence now moves faster than static surveys can capture. As tens of thousands of preprints appear each year, the bottleneck is no longer writing prose for a known topic. Instead, two upstream problems must be solved. It must first be decided when and where a new survey is warranted. It must then be tracked how a domain evolves without erasing its history. Existing automated tools operate within a single static review. A fixed topic is assumed in advance, and flat outlines are rebuilt from scratch on each run. As a result, emerging areas are missed during early citation lag, and taxonomy continuity is lost across updates. To address both problems, \sys{} is introduced as a structural framework operating above individual reviews. At the macro level, emerging domains are discovered and named from open scholarly structure without predefined categories. This discovery combines bibliographic coupling, researcher migration, survey coverage, and public ecosystem activity. Once a new area is detected, a living domain genealogy is maintained at the micro level. Epistemic triples are extracted from full manuscripts, leaves are refined by gated local splitting, and shared principles are linked across branches by retroactive lifting. Synchronized survey views are then compiled incrementally with verbatim verification. Across historical backtests, contemporary streams, and recent benchmarks, nascent domains are detected months ahead of survey waves. Meanwhile, taxonomic stability and verifiable attribution are preserved where static or full regeneration pipelines fail. Our code is available at \url{https://github.com/Hoyant-Su/SciLineage}.

\vspace{5pt}
\hrule height 0.5pt \vspace{6pt}

\noindent\begin{minipage}{\textwidth}
\centering
\includegraphics[width=0.96\textwidth]{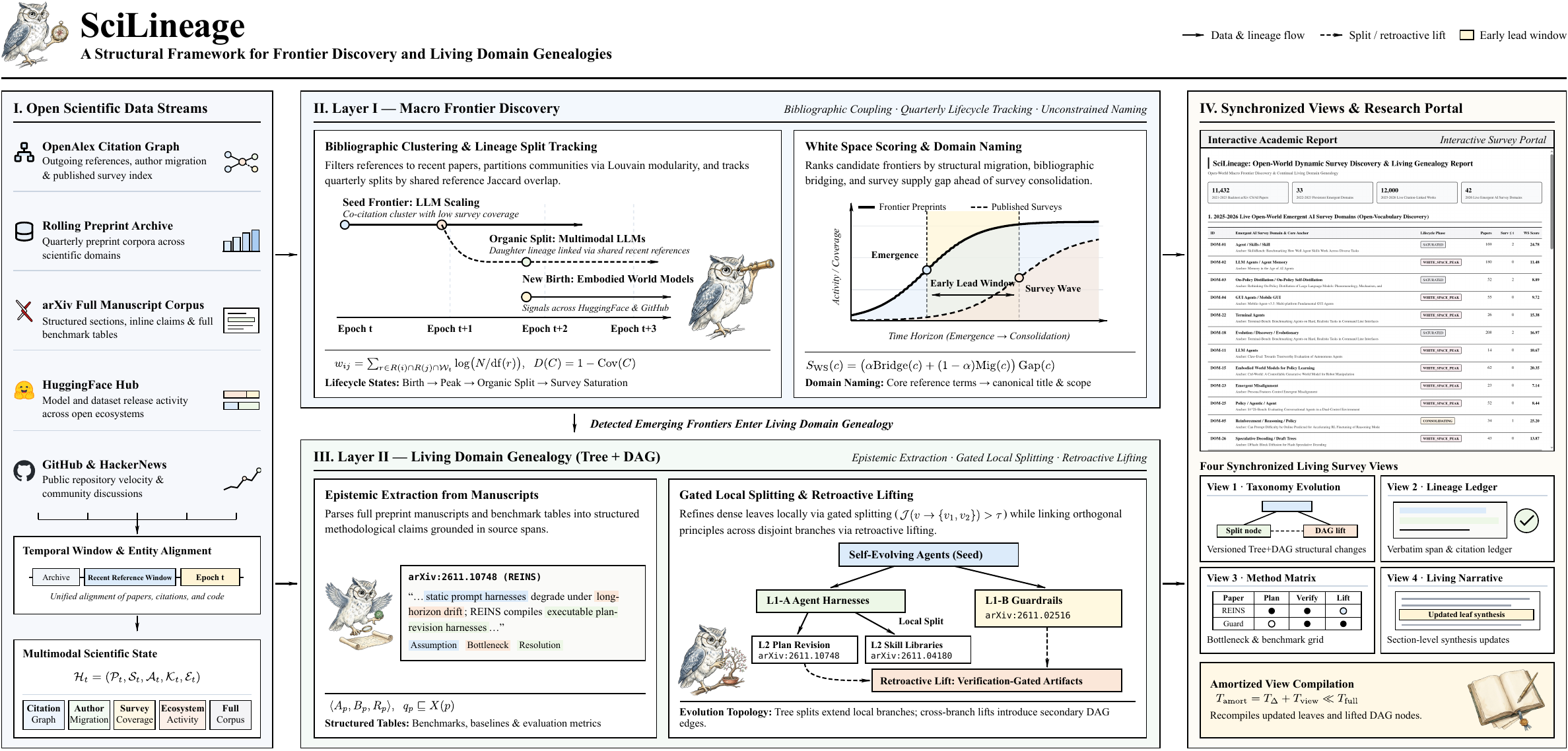}
\vspace{-2pt}
\captionof{figure}{\textbf{Architectural overview of \textsc{SciLineage}.} \textbf{Stage I}, alignment of five open scientific data streams into a multimodal scientific state. \textbf{Stage II} (Layer I), open discovery of emerging domains via bibliographic coupling, quarterly lineage tracking, white space scoring, and unconstrained naming. \textbf{Stage III} (Layer II), epistemic extraction from full manuscripts under verbatim verification, followed by living genealogy evolution via gated local splitting and retroactive lifting. \textbf{Stage IV}, incremental compilation of four synchronized survey views alongside an interactive research portal.}
\label{fig:hero_overview}
\end{minipage}

\clearpage

\section{Introduction}
\label{sec:intro}

Survey papers remain the primary medium through which artificial intelligence researchers compress hundreds of concurrent preprints into shared taxonomies, comparison tables, and open research agendas \citep{zhao2023llmsurvey,wang2024agentsurvey,gao2023ragsurvey}. Recent LLM synthesis pipelines, including AutoSurvey \citep{wang2024autosurvey}, SurveyX \citep{liang2025surveyx}, SurveyForge \citep{yan2025surveyforge}, STORM \citep{shao2024storm}, and OpenScholar \citep{asai2024openscholar}, have substantially reduced the effort required to draft a single review. Yet treating literature synthesis as a static writing task overlooks a deeper structural bottleneck. When thousands of preprints appear every quarter, two upstream questions remain unanswered by any single survey generator.

First, it must be determined \emph{when and where a survey should be written}. Existing systems assume that the topic has already been selected and that prior reviews remain current. Citation counts fail at the research frontier because citations lag publication by months, leaving new research areas invisible during their formative stage \citep{fortunato2018science}. Raw publication volume and keyword frequency are even less reliable, as mature, heavily surveyed topics continue to produce high paper counts long after their core ideas have stabilized. Meanwhile, once a static survey is published, its bibliography immediately falls behind active frontier literature, opening a widening gap between what is indexed in the survey and what is actually cited by the community \citep{elliott2017living,elliott2021living}.

Second, a continual system must capture \emph{how domain structure evolves over time}. Static taxonomies freeze early categories and gradually turn into bloated, overly broad clusters. Conversely, regenerating an entire taxonomy from scratch induces \emph{taxonomy amnesia}. Branch identifiers vanish, papers are reassigned unpredictably across revisions, and the derivation of a new paradigm from an earlier bottleneck can no longer be traced. Moreover, major conceptual breakthroughs rarely stay inside a single branch of a legacy tree. Orthogonal ideas frequently span disjoint branches, such as executable verification artifacts unifying agent harnesses, skill libraries, and safety guardrails, which requires a richer structure than a flat partition or a destructive rewrite.

To address both problems within a unified framework, \sys{} is introduced as a meta-level survey synthesis system operating above individual static reviews (Figure~\ref{fig:hero_overview}). Rather than relying on surface word counts or static prompting, macro prioritization is grounded in open structural signals of the research community, including bibliographic coupling \citep{kessler1963bibliographic}, author migration across communities, existing survey supply, and public model and dataset releases \citep{priem2022openalex}. At the micro level, a versioned domain genealogy is maintained so that historical lineage is preserved as new papers arrive.

\paragraph{Summary of Contributions.}
This work makes four contributions. First, an empirical audit of AI survey lifecycles is conducted at scale. This study quantifies citation blindness at the frontier, identifies a timing effect in survey impact, and measures reference coverage decay after publication. Second, unconstrained frontier discovery and white space prediction are formulated from open scholarly structure. Candidate domains are discovered and ranked from citation graphs, author migration, survey supply gaps, and ecosystem activity without predefined categories. Third, a living domain genealogy is introduced for continual synthesis. Epistemic triples are extracted from full manuscripts, leaves are refined by gated local splitting, and shared principles are linked across branches by retroactive lifting, supported by formal stability and complexity bounds. Fourth, a broad evaluation suite is established. The framework is validated across historical backtests, continual replays under noise, recent frontier streams, verbatim provenance checks, full manuscript ingestion ablations, and incremental compilation of multiple views.

\clearpage
\section{Related Work}
\label{sec:related}

\sys{} sits at the intersection of four research traditions, covering automated survey generation, continual taxonomy induction, structural bibliometrics and science of science, and living evidence synthesis with verifiable attribution. Table~\ref{tab:related_matrix} summarizes the structural differences between \sys{} and representative prior systems.

\begin{table*}[t]
\centering
\caption{\textbf{Positioning \sys{} against prior literature synthesis, taxonomy evolution, and bibliometric systems.} Unlike static survey writers or social media taxonomy updaters, \sys{} unifies macro structural white space prediction, existing survey lifecycle auditing, lineage preserving retroactive lifting, full manuscript experimental extraction, and verbatim provenance verification.}
\label{tab:related_matrix}
\footnotesize
\resizebox{\textwidth}{!}{%
\setlength{\tabcolsep}{4pt}
\begin{tabular}{@{}lcccccc@{}}
\toprule
\textbf{System / Paradigm} & \textbf{Survey Audit} & \textbf{White Space} & \textbf{Continual} & \textbf{Retroactive} & \textbf{Full Manuscript} & \textbf{Verbatim} \\
 & \textbf{\& Decay} & \textbf{Prediction} & \textbf{Stability} & \textbf{Lifting} & \textbf{Tables} & \textbf{PGR = 100\%} \\
\midrule
AutoSurvey \citep{wang2024autosurvey} & -- & -- & Static & -- & Abstract & -- \\
SurveyX / SurveyForge \citep{liang2025surveyx,yan2025surveyforge} & -- & -- & Static & -- & Partial & -- \\
STORM / OpenScholar \citep{shao2024storm,asai2024openscholar} & -- & -- & Static & -- & Passages & Partial \\
TaxoGen / TaxoExpan \citep{zhang2018taxogen,shen2020taxoexpan} & -- & -- & Static / Local & -- & Abstract & -- \\
TnT-LLM / TopicGPT \citep{wan2024tntllm,pham2024topicgpt} & -- & -- & Batch & -- & Abstract & -- \\
EvoTaxo \citep{li2026evotaxo} & -- & -- & Stream & -- & Social Text & -- \\
CiteSpace II \citep{chen2006citespace} & Descriptive & Burst Only & Batch & -- & Metadata & -- \\
\midrule
\textbf{\sys{} (Ours)} & \textbf{Yes} & \textbf{Yes} & \textbf{Gated} & \textbf{Lineage Safe} & \textbf{Full Manuscript} & \textbf{Deterministic} \\
\bottomrule
\end{tabular}%
}
\end{table*}

\paragraph{Automated Survey Generation and Scientific Agents.}
Recent LLM pipelines automate outline planning and section drafting for a fixed topic. AutoSurvey \citep{wang2024autosurvey} combines two stage retrieval with parallel section generation, while SurveyX \citep{liang2025surveyx} and SurveyForge \citep{yan2025surveyforge} add structured attribute extraction, outline priors, and memory guided writing. STORM \citep{shao2024storm} produces encyclopedic articles through simulated interviews from multiple perspectives. Scientific synthesis agents such as LitLLM \citep{agarwal2024litllm}, PaperQA2 \citep{skarlinski2024paperqa2}, OpenScholar \citep{asai2024openscholar}, and The AI Scientist \citep{lu2024aiscientist} further improve citation retrieval and automated experimentation. However, all of these systems treat the topic as a fixed input and output a single static document. None evaluates whether a topic is sparsely surveyed, tracks how existing surveys lose coverage after publication, or maintains a persistent genealogy across epochs.

\paragraph{Taxonomy Induction and Continual Topic Evolution.}
Classical unsupervised taxonomy builders such as TaxoGen \citep{zhang2018taxogen} and TaxoExpan \citep{shen2020taxoexpan} learn hierarchical clusters or attach new terms to fixed seed trees. LLM taxonomy frameworks including TnT-LLM \citep{wan2024tntllm}, TopicGPT \citep{pham2024topicgpt}, Chain-of-Layer \citep{zeng2024chainoflayer}, and GraphRAG \citep{edge2024graphrag} build topic hierarchies from document collections, yet they operate mainly in static batch mode. Closest to our continual evolution layer is EvoTaxo \citep{li2026evotaxo}, which updates taxonomies over streaming social media posts. By contrast, scientific literature requires tracking epistemic assumptions and bottlenecks rather than surface topics, bounding structural drift through gated local splits, and linking orthogonal ideas through \rlift{} edges that keep prior paths intact.

\paragraph{Structural Bibliometrics and Science of Science.}
Bibliometrics has long shown that citation topology reveals underlying intellectual structure. Bibliographic coupling \citep{kessler1963bibliographic} links contemporary papers through shared outgoing references and provides an immediate signal before citations accumulate, whereas co-citation \citep{small1973cocitation} reflects retrospective consensus. Burst detection \citep{kleinberg2003bursty} and trend mapping in CiteSpace II \citep{chen2006citespace} identify abrupt shifts in scholarly output. Science of science studies further show that unusual reference combinations across communities predict major breakthroughs \citep{uzzi2013atypical}, that team structure shapes disruptive versus developmental work \citep{wu2019large}, and that open graphs such as OpenAlex \citep{priem2022openalex} enable reproducible auditing at scale \citep{fortunato2018science}. In \sys{}, these structural signals are combined into a white space predictor and coupled directly with continual taxonomy synthesis.

\paragraph{Living Evidence Synthesis, Grounded Attribution, and LLM Evaluation.}
In clinical medicine, living systematic reviews \citep{elliott2017living,elliott2021living} established the value of continually updated syntheses over static snapshots, although updates remained largely manual. In NLP, attribution benchmarks including ALCE \citep{gao2023alce}, AIS \citep{rashkin2023ais}, and FActScore \citep{min2023factscore} showed how often fluent LLM summaries fabricate claims or misattribute citations. For complex open outputs, LLM-as-a-Judge protocols \citep{zheng2023judging} provide scalable assessment when paired with blinded evaluation and objective structural metrics. In \sys{}, every extracted claim is verified as an exact substring of its source manuscript, and blinded area chair evaluation is combined with four objective structural metrics.

\section{Method}
\label{sec:method}

\sys{} couples two layers, a macro survey-for-survey engine (Layer I) and a living genealogy engine (Layer II), connected by a deterministic provenance ledger and an amortized multiple view compiler (Figure~\ref{fig:hero_overview}). We first formalize the multimodal scientific state and the three coupled tasks, and then detail each architectural component and its formal guarantees.

\subsection{Problem Formulation and Multimodal Scientific State}
\label{sec:problem}

Let $\mathcal{T} = \{t_1, t_2, \dots, t_M\}$ denote discrete observation epochs such as monthly or quarterly windows. At epoch $t$, \sys{} observes an open scholarly ecosystem represented as a temporal heterogeneous graph $\mathcal{H}_t = (\mathcal{P}_t, \mathcal{S}_t, \mathcal{A}_t, \mathcal{K}_t, \mathcal{E}_t)$. In this representation, $\mathcal{P}_t$ denotes research papers published up to epoch $t$, each carrying a title, abstract, publication date, primary topic $c(p) \in \mathcal{C}$, outgoing reference set $R(p)$, author set $A(p)$, and optional full manuscript $X(p)$. The subset $\mathcal{S}_t \subseteq \mathcal{P}_t$ denotes published survey and review articles with citation trajectories and topic tags, while $\mathcal{A}_t$ denotes researchers and institutional affiliations linked to papers via authorship edges. Open ecosystem artifacts such as HuggingFace Hub models, datasets, download counts, and community discussions are captured in $\mathcal{K}_t$, and $\mathcal{E}_t$ collects directed citation edges $(p \to r)$ for $r \in R(p)$, authorship edges $(a, p)$, and topic memberships.

\subsubsection{Survey Timing Audit and Coverage Decay}
For any topic $c \in \mathcal{C}$, let $\mathcal{S}_t(c) = \{s_1, s_2, \dots, s_k\}$ denote the published surveys in topic $c$ ordered by publication date. Each survey $s_i$ is assigned an entry rank $r(s_i) = i$, which partitions surveys into early ($r \in [1, 3]$), consolidation ($r \in [4, 10]$), and late ($r \ge 11$) cohorts. To measure obsolescence after publication, let $R_{\text{active}}(c, \tau)$ denote the top-$K$ outgoing references most frequently cited by primary papers in topic $c$ during month $\tau$. At lag $\Delta \in \{0, 3, 6, 9\}$ months after the publication month $\tau_s$ of survey $s$, bibliographic coverage is defined as
\begin{equation}
    \mathrm{Cov}(s, \Delta) = \frac{|R(s) \cap R_{\text{active}}(c(s), \tau_s + \Delta)|}{|R_{\text{active}}(c(s), \tau_s + \Delta)|}.
    \label{eq:cov_decay}
\end{equation}
Equation~\eqref{eq:cov_decay} measures the fraction of the frontier's active reference set that a static survey still covers $\Delta$ months after release.

\subsubsection{Structural Survey White Space Prediction}
Given only observations in a historical window $H_1$, the goal is to rank candidate topics $c \in \mathcal{C}$ by their unrealized need for a new survey in the future window $H_2$. A topic constitutes a survey white space when research activity accelerates sharply in $H_2$ while existing survey supply remains sparse. Formally, let $N_{H_1}(c)$ and $N_{H_2}(c)$ be the paper counts in $H_1$ and $H_2$, and let $S_{H_1}(c)$ be the number of surveys published in topic $c$ prior to $H_2$. The realized future white space ground-truth utility is
\begin{equation}
    y_{\text{WS}}(c) = \frac{N_{H_2}(c) - N_{H_1}(c)}{N_{H_1}(c)} \cdot \frac{1}{\log_2(2 + S_{H_1}(c))}.
    \label{eq:ws_gt}
\end{equation}
The target $y_{\text{WS}}(c)$ is withheld at prediction time. Any valid predictor must score topics solely from $H_1$ signals and is evaluated by top-$K$ ranking metrics ($\mathrm{P@5}$, $\mathrm{P@10}$, $\mathrm{R@15}$, $\mathrm{NDCG@10}$) against the realized white spaces.

\subsubsection{Living Domain Genealogy Evolution}
Once a frontier topic $c$ is selected for tracking, a versioned living domain genealogy $\mathcal{G}_t = (V_t, E_t^{\text{tree}}, E_t^{\text{lift}}, \phi_t)$ is maintained across epochs $t = 1, \dots, T$. Here $(V_t^{\text{tree}}, E_t^{\text{tree}})$ is a rooted taxonomy tree whose leaves correspond to methodological subparadigms. The set $V_t^{\text{lift}}$ contains retroactive abstraction nodes linked by secondary directed edges $E_t^{\text{lift}} \subseteq V_t^{\text{lift}} \times V_t^{\text{leaf}}$, forming a DAG above the tree while retaining historical paths. Each incoming paper $p$ is mapped by $\phi_t: \mathcal{P}_{\le t} \to V_t^{\text{leaf}}$ to a primary leaf, together with its lineage path $\pi(p)$ and epistemic triple $\langle A_p, B_p, R_p \rangle$.

Living genealogies are evaluated along five axes. Temporal Edit Stability ($\tes \in [0,1]$) measures the fraction of prior papers whose ancestor lineage remains intact from epoch $t-1$ to $t$, allowing refinement into a direct child leaf. Branch Survival Rate ($\bsr \in [0,1]$) measures the fraction of active branch identifiers at epoch $t-1$ that remain addressable at epoch $t$. Intra-Leaf Semantic Coherence ($\isc \in [0,1]$) computes the leaf-size-weighted mean pairwise cosine similarity within each leaf, whereas Inter-Leaf Separation ($\ins \in [0,1]$) computes the mean pairwise cosine distance between distinct leaf centroids. Finally, Provenance Grounding Rate ($\pgr \in [0,1]$) measures the fraction of extracted claims verified as exact normalized substrings of the source manuscript.

\subsection{Macro Frontier Discovery and White Space Scoring}
Surface keyword frequency and raw citation counts fail to forecast emerging survey white spaces because high keyword volume reflects mature, saturated areas while incoming citations suffer a lag of several months. To operate without predefined topic taxonomies, Layer I is organized into three coupled stages matching Figure~\ref{fig:hero_overview}.

\paragraph{Bibliographic Clustering Weighted by Reference Recency.}
At each epoch $t$, outgoing references are restricted to a sliding recent reference window $\mathcal{W}_t$ of papers published within $[t - \Delta_a, t]$, so that older classics do not merge unrelated modern areas. For any two preprints $i$ and $j$ in the active slice, bibliographic coupling is weighted by inverse document frequency over $\mathcal{W}_t$,
\begin{equation}
    w_{ij} = \sum_{r \in R(i) \cap R(j) \cap \mathcal{W}_t} \log\!\left(\frac{N}{\mathrm{df}(r)}\right),
    \label{eq:idf_coupling}
\end{equation}
where $N$ is the slice corpus size and $\mathrm{df}(r)$ is the number of active papers citing reference $r$. This weighted coupling graph is partitioned via Louvain modularity to obtain candidate communities $C$ without a fixed label space. Published surveys are then matched against the core recent references of $C$ to define the survey coverage deficit $D(C) = 1 - \mathrm{Cov}(C)$.

\paragraph{Quarterly Lifecycle Tracking and Unconstrained Domain Naming.}
To separate transient noise from persistent emerging areas, communities are linked across consecutive quarterly slices using Jaccard overlap over their core recent reference sets. High mutual overlap indicates a continuing lineage, a single parent matching two disjoint daughters indicates a domain split, and a cohesive cluster with no historical parent marks a newly emerging area. For each active lineage, a canonical domain title and scope boundary are generated from its most discriminative papers and titles.

\paragraph{Structural White Space Scoring.}
To rank candidate domains or disciplinary topics $c$ by synthesis urgency, three immediate structural indicators are computed from prior window signals $H_1$. Bibliographic bridging across communities ($\mathrm{Bridge}_{H_1}(c)$) measures the fraction of papers in $c$ whose outgoing references span at least two distinct communities outside the core reference cluster of $c$ \citep{kessler1963bibliographic,uzzi2013atypical}. Researcher migration velocity ($\mathrm{Mig}_{H_1}(c)$) uses authorship histories in $\mathcal{A}_{H_1}$ to measure the fraction of active authors publishing in $c$ during late $H_1$ whose prior primary domain was $c' \neq c$, capturing methodological convergence before citations accumulate. The inverse survey supply factor ($\mathrm{Gap}_{H_1}(c) = \big(\log_2(2 + S_{H_1}(c))\big)^{-1}$) discounts areas already saturated with reviews. These three signals are combined into the White Space Score,
\begin{equation}
    S_{\text{WS}}(c) = \Big(\alpha \cdot \mathrm{Bridge}_{H_1}(c) + (1 - \alpha) \cdot \mathrm{Mig}_{H_1}(c)\Big) \cdot \mathrm{Gap}_{H_1}(c),
    \label{eq:ws_score}
\end{equation}
where $\alpha = 0.5$ balances bridging and migration. Prioritized frontiers are further verified against HuggingFace Hub, GitHub, and HackerNews activity in $\mathcal{K}_t$ to confirm early infrastructure bursts where benchmark datasets and public repositories outpace published surveys.

\subsection{Micro Epistemic Extraction and Living Genealogy Evolution}

\paragraph{Epistemic Extraction from Full Manuscripts.}
Abstracts frequently omit secondary benchmarks, compared baselines, and ablation tables. Whenever full manuscript content $X(p)$ is available, the introduction, method, and experimental tables are parsed alongside the abstract to extract an epistemic triple $\langle A_p, B_p, R_p \rangle$ capturing the inherited assumption $A_p$, the diagnosed bottleneck $B_p$, and the proposed resolution mechanism $R_p$, together with lists of benchmarks, baselines, and evaluation metrics. Each extracted claim is paired with a verbatim evidence span $q_p$ and verified against $\mathrm{norm}(q_p) \sqsubseteq \mathrm{norm}(X(p))$ before admission, so unsupported claims are rejected.

\paragraph{Normalized Gated Local Bifurcation.}
When new papers arrive at epoch $t$, each paper is assigned to its closest leaf $v \in V_{t-1}^{\text{leaf}}$. For any leaf satisfying $|P(v)| \ge m_{\min}$, a candidate split $v \to \{v_1, v_2\}$ is accepted when its normalized coherence gain exceeds the stability penalty,
\begin{equation}
    \mathcal{J}(v \to \{v_1, v_2\}) = \frac{\isc(\{v_1, v_2\}) - \isc(v)}{\max(\isc(v), \epsilon)} - \lambda \cdot \frac{|P(v)|}{|\mathcal{P}_{\le t}|} > \tau,
    \label{eq:churn_gate}
\end{equation}
where $\epsilon = 0.05$ stabilizes the denominator, $\lambda > 0$ weights structural churn by the affected paper share, and $\tau$ is the acceptance threshold. An accepted \bif{} operation appends $\{v_1, v_2\}$ as children of $v$, preserving the identifier of $v$ and all sibling subtrees.

\paragraph{Retroactive Lifting Across Branches.}
Local bifurcations preserve tree stability but cannot represent orthogonal breakthroughs spanning disjoint branches. When bottleneck overlap across leaves exceeds threshold $\gamma$, \rlift{} inspects epistemic triples $\langle A_p, B_p, R_p \rangle$ across leaves, identifies paper clusters spanning at least two branches that share a resolution mechanism, and adds a secondary DAG node $u \in V_t^{\text{lift}}$ linked to those leaves. Because \rlift{} is additive on $E_t^{\text{lift}}$, every paper retains its original tree lineage $\pi(p)$ alongside the new conceptual link. Algorithm~\ref{alg:scilineage} formalizes the continual update procedure.

\begin{algorithm}[t]
\caption{\sys{} Continual Epoch Update}
\label{alg:scilineage}
\begin{algorithmic}[1]
\Require $\mathcal{G}_{t-1} = (V_{t-1}, E_{t-1}^{\text{tree}}, E_{t-1}^{\text{lift}}, \phi_{t-1})$, $\Delta \mathcal{P}_t$, $(\tau, \lambda, \gamma, m_{\min})$
\Ensure $\mathcal{G}_t = (V_t, E_t^{\text{tree}}, E_t^{\text{lift}}, \phi_t)$, $\mathcal{L}_t$
\State $V_t \gets V_{t-1},\; E_t^{\text{tree}} \gets E_{t-1}^{\text{tree}},\; E_t^{\text{lift}} \gets E_{t-1}^{\text{lift}},\; \phi_t \gets \phi_{t-1},\; \mathcal{L}_t \gets \mathcal{L}_{t-1}$
\For{$p \in \Delta \mathcal{P}_t$}
    \State $(\langle A_p, B_p, R_p \rangle, q_p) \gets \mathrm{Extract}(X(p))$
    \If{$\mathrm{norm}(q_p) \sqsubseteq \mathrm{norm}(X(p))$}
        \State $\mathcal{L}_t \gets \mathcal{L}_t \cup \{(p, \langle A_p, B_p, R_p \rangle, q_p)\}$
    \EndIf
    \State $v^* \gets \arg\max_{v \in V_t^{\text{leaf}}} \mathrm{sim}(p, v)$,\quad $\phi_t(p) \gets v^*$,\quad $\pi(p) \gets \mathrm{Path}(E_t^{\text{tree}}, v^*)$
\EndFor
\For{$v \in V_t^{\text{leaf}}$ \textbf{with} $|P(v)| \ge m_{\min}$}
    \State $\{v_1, v_2\} \gets \mathrm{Partition}(P(v))$
    \If{$\mathcal{J}(v \to \{v_1, v_2\}) > \tau$} \Comment{Eq.~\eqref{eq:churn_gate}}
        \State $V_t^{\text{tree}} \gets V_t^{\text{tree}} \cup \{v_1, v_2\}$,\quad $E_t^{\text{tree}} \gets E_t^{\text{tree}} \cup \{(v, v_1), (v, v_2)\}$
    \EndIf
\EndFor
\For{$U \in \mathrm{LiftClusters}(V_t^{\text{leaf}}, \mathcal{L}_t, \gamma)$ \textbf{with} $|\mathrm{Leaves}(U)| \ge 2$}
    \State $V_t^{\text{lift}} \gets V_t^{\text{lift}} \cup \{u_U\}$,\quad $E_t^{\text{lift}} \gets E_t^{\text{lift}} \cup \{(u_U, v) \mid v \in \mathrm{Leaves}(U)\}$
\EndFor
\State \Return $\mathcal{G}_t = (V_t, E_t^{\text{tree}}, E_t^{\text{lift}}, \phi_t)$, $\mathcal{L}_t$
\end{algorithmic}
\end{algorithm}

\subsection{Amortized Compilation of Multiple Views and Formal Guarantees}
From $\mathcal{G}_t$ and the provenance ledger $\mathcal{L}_t$, four synchronized survey views are compiled directly, namely a taxonomy overview, an epistemic lineage matrix, a benchmark comparison table, and an open frontier narrative. The first three views are generated deterministically, whereas the narrative view is produced by a single compact LLM call conditioned on leaf summaries and lifted principles. Three structural guarantees follow from this design (proofs are given in Appendix~\ref{app:proofs}).

\begin{proposition}[Temporal Stability and Branch Survival Lower Bound]
\label{prop:stability}
Under Algorithm~\ref{alg:scilineage}, every historical branch identifier $v \in V_{t-1}^{\text{tree}}$ satisfies $v \in V_t^{\text{tree}}$, yielding $\bsr(\mathcal{G}_{t-1}, \mathcal{G}_t) = 1.0$. Moreover, if at most $k$ local bifurcations occur at epoch $t$ with maximum split leaf size $m_{\max}$, then $\tes(\mathcal{G}_{t-1}, \mathcal{G}_t) \ge 1 - \frac{k \cdot m_{\max}}{|\mathcal{P}_{\le t-1}|}$ under strict exact leaf matching, and $\tes = 1.0$ under ancestor preserving lineage continuity.
\end{proposition}

\begin{proposition}[Lineage Preserving Retroactive Abstraction Invariant]
\label{prop:lineage}
For every retroactive lift $u \in V_t^{\text{lift}}$ reframing paper set $P(u)$ across legacy leaves $\{v^{(1)}, \dots, v^{(r)}\}$ ($r \ge 2$), the tree path $\pi(p)$ of every $p \in P(u)$ remains invariant before and after \rlift{}. Consequently, \rlift{} strictly increases retroactive connectivity without inducing any destructive edit cost on $(V_t^{\text{tree}}, E_t^{\text{tree}})$.
\end{proposition}

\begin{proposition}[Multiple View Amortization Complexity]
\label{prop:amortization}
Given $N$ papers and $V$ requested survey views, full LLM survey synthesis incurs $\mathcal{O}(V \cdot N)$ prompt token complexity and $V$ full-corpus LLM calls. Conditioning $V - 1$ structural views on $\mathcal{G}_t$ and $\mathcal{L}_t$ reduces compilation complexity to $\mathcal{O}(|V_t^{\text{leaf}}| + |V_t^{\text{lift}}|)$ prompt tokens with a single LLM narrative call, achieving asymptotic prompt compression proportional to $\frac{V \cdot N}{|V_t^{\text{leaf}}|}$.
\end{proposition}

\section{Experimental Setup}
\label{sec:setup}

Both layers of \sys{} are evaluated on benchmarks constructed from public scholarly archives, including OpenAlex, arXiv, HuggingFace Hub, GitHub, and HackerNews.

\paragraph{Macro Corpora and Survey Archives.}
For macro auditing and white space prediction, an annual corpus of 107,998 AI papers is collected from OpenAlex across December 2025 through November 2026 (9,000 papers per month). This corpus is used to measure citation blindness, bottleneck signal availability, and frontier acceleration, paired with HuggingFace Hub release statistics across six frontiers. In addition, an archive of 3,200 AI surveys published between 2023 and 2026 across 52 topics is assembled to audit entry timing and coverage decay after publication. White space prediction from H1 to H2 is evaluated on 12,000 citation- and author-linked AI papers spanning 45 candidate topics and 15 realized white spaces. Historical validation is performed on a 2021 to 2023 archive of 11,432 arXiv CS/AI preprints and 4,126 published surveys.

\paragraph{Continual Replay and Recent Frontier Benchmarks.}
Long-horizon genealogy evolution is evaluated through 12-month deterministic replays over 892 streamed papers drawn from 3,336 frontier matches across Test-Time Scaling, Self-Evolving Agents, and Multimodal World Models. Robustness is further tested by injecting up to 40\% off topic noise. Semantic evolution on unseen literature is evaluated on 144 arXiv preprints from November and December 2026 across Self-Evolving Agents, Test-Time Scaling \citep{snell2024scaling}, and GUI Agents. Each frontier contains 48 papers partitioned chronologically into four epochs of 12 papers.

\paragraph{Baselines, Evaluation Protocol, and Systems Ablations.}
Five regimes are compared under the same backbone LLM on the recent frontier benchmark. Static-LLM freezes the Epoch 1 tree, Regen-LLM rebuilds the taxonomy from scratch at every epoch to model static survey writers such as AutoSurvey, Inc-LLM performs unconstrained incremental splitting, SciLineage-Sym uses symbolic split triggers only, and full \sys{} combines gated semantic bifurcation with retroactive lifting. All 15 final taxonomies are anonymized and scored by a blinded area chair LLM judge \citep{zheng2023judging} on a 1 to 5 scale for Coverage, Orthogonality, Granularity, and Survey Utility. Dedicated ablations further evaluate verbatim provenance grounding over 24 papers (72 claims), four view compilation cost over 48 papers, and full manuscript versus abstract extraction over eight preprints.

\section{Empirical Results}
\label{sec:results}

\subsection{Macro Auditing and White Space Discovery}

\begin{figure}[t]
\centering
\includegraphics[width=\textwidth]{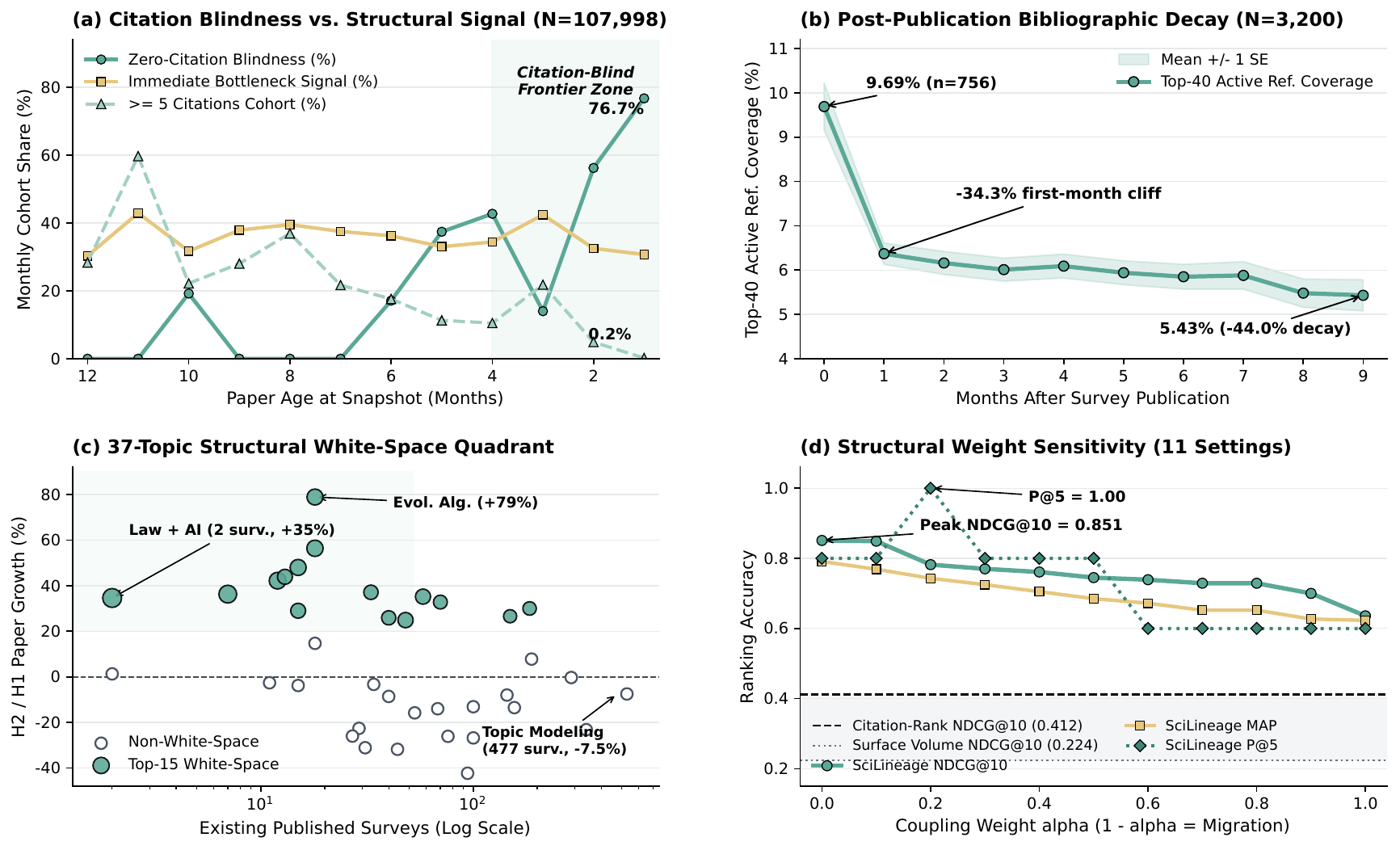}
\caption{\textbf{Macro survey empirical landscape.} \textbf{(a)} Zero citation rate versus observable bottleneck markers by paper age across 107,998 OpenAlex AI papers. \textbf{(b)} Monthly coverage of top 40 active frontier references after publication across 3,200 AI surveys. \textbf{(c)} Candidate topics plotted by existing survey supply against H2 over H1 growth, separating growing white spaces from contracting saturated domains. \textbf{(d)} Sensitivity of \textsc{SciLineage} across the coupling weight $\alpha$ compared against Citation Rank and Surface Volume.}
\label{fig:macro_landscape}
\end{figure}

The empirical evaluation begins with Layer I. Citation blindness and static survey decay are first measured on the annual corpus. Structural signals are then tested on white space prediction and domain discovery across eras, as summarized in Figure~\ref{fig:macro_landscape}.

\paragraph{Citation Blindness at the Research Frontier.}
As shown in Figure~\ref{fig:macro_landscape}(a), citation-based ranking is structurally blind during the formative months of an emerging AI subfield. Over three quarters of one-month-old papers (76.7\%) and 42.7\% of four-month-old papers have zero citations, whereas explicit methodological bottleneck markers in titles and abstracts remain immediately observable across every monthly cohort regardless of paper age.

\paragraph{Timing Impact and Coverage Decay of Existing Surveys.}
Beyond citation lag on individual papers, auditing 3,200 published AI surveys across 52 topics reveals two structural patterns (Table~\ref{tab:scene1_surveys} and Figure~\ref{fig:macro_landscape}(b)). First, among mature 2023--2025 surveys, articles published during the consolidation window (topic rank 4--10) achieve the highest median and upper-tail citations (median 60 and P90 324), outperforming both premature early entries and crowded late entries. Second, even in its publication month, a static survey indexes only 9.69\% of the top 40 active frontier references cited by concurrent papers in its topic, dropping by 34.3\% within one month and decaying by 44.0\% after nine months.

\begin{table*}[t]
\centering
\caption{\textbf{Annual lifecycle audit of 3,200 published AI surveys (2023--2026, 52 topics) and 10-month reference coverage decay after publication.} Left block, citation quantiles by publication year and chronological topic entry rank. Right block, monthly coverage decay ($\pm$SE) from publication month $+0$ to $+9$. Best mature median/P90 timing cohort in \textbf{bold}, second best \underline{underlined}.}
\label{tab:scene1_surveys}
\footnotesize
\resizebox{\textwidth}{!}{%
\begin{tabular}{@{}llrrrrr@{\hspace{16pt}}llrrr@{}}
\toprule
\textbf{Year} & \textbf{Timing Cohort} & \textbf{$n$} & \textbf{Med.} & \textbf{Mean} & \textbf{P75} & \textbf{P90} & \textbf{Lag} & \textbf{Samples} & \textbf{Top-40 Cov.\ (\%)} & \textbf{Rel.\ Decay} \\
\midrule
2023 & Early (Rank 1--3) & 134 & 47.0 & 119.5 & 135.0 & 287.0 & $+0$m & 756 & $9.69 \pm 0.53$ & $0.0\%$ \\
2023 & Mid (Rank 4--10) & 190 & 50.0 & 132.4 & 136.0 & 298.0 & $+1$m & 736 & $6.37 \pm 0.24$ & $-34.3\%$ \\
2023 & Late (Rank 11+) & 476 & 52.0 & 187.7 & 122.0 & 324.0 & $+2$m & 702 & $6.16 \pm 0.26$ & $-36.4\%$ \\
\cmidrule(r){1-7}
2024 & Early (Rank 1--3) & 3 & 26.0 & 48.0 & 95.0 & 95.0 & $+3$m & 636 & $6.01 \pm 0.26$ & $-38.0\%$ \\
2024 & Mid (Rank 4--10) & 62 & 77.0 & 157.8 & 198.0 & 333.0 & $+4$m & 610 & $6.09 \pm 0.27$ & $-37.2\%$ \\
2024 & Late (Rank 11+) & 735 & 67.0 & 182.7 & 151.0 & 376.0 & $+5$m & 554 & $5.94 \pm 0.27$ & $-38.7\%$ \\
\cmidrule(r){1-7}
2025 & Early (Rank 1--3) & 5 & 27.0 & 32.8 & 29.0 & 51.0 & $+6$m & 490 & $5.85 \pm 0.28$ & $-39.6\%$ \\
2025 & Mid (Rank 4--10) & 25 & 45.0 & 62.2 & 72.0 & 104.0 & $+7$m & 427 & $5.88 \pm 0.31$ & $-39.3\%$ \\
2025 & Late (Rank 11+) & 770 & 41.0 & 108.7 & 93.0 & 207.0 & $+8$m & 355 & $5.48 \pm 0.32$ & $-43.4\%$ \\
\midrule
\textbf{2023--25} & Early (Rank 1--3) & 142 & 47.0 & 117.0 & 132.0 & 282.0 & $+9$m & 288 & $5.43 \pm 0.35$ & $-44.0\%$ \\
\textbf{2023--25} & \textbf{Mid (Rank 4--10)} & 277 & \textbf{60.0} & \underline{131.7} & \textbf{149.0} & \textbf{324.0} & --- & --- & --- & --- \\
\textbf{2023--25} & Late (Rank 11+) & 1,981 & \underline{53.0} & \textbf{155.0} & \underline{124.0} & \underline{290.0} & --- & --- & --- & --- \\
\bottomrule
\end{tabular}%
}
\end{table*}

\begin{figure}[t]
\centering
\includegraphics[width=\textwidth]{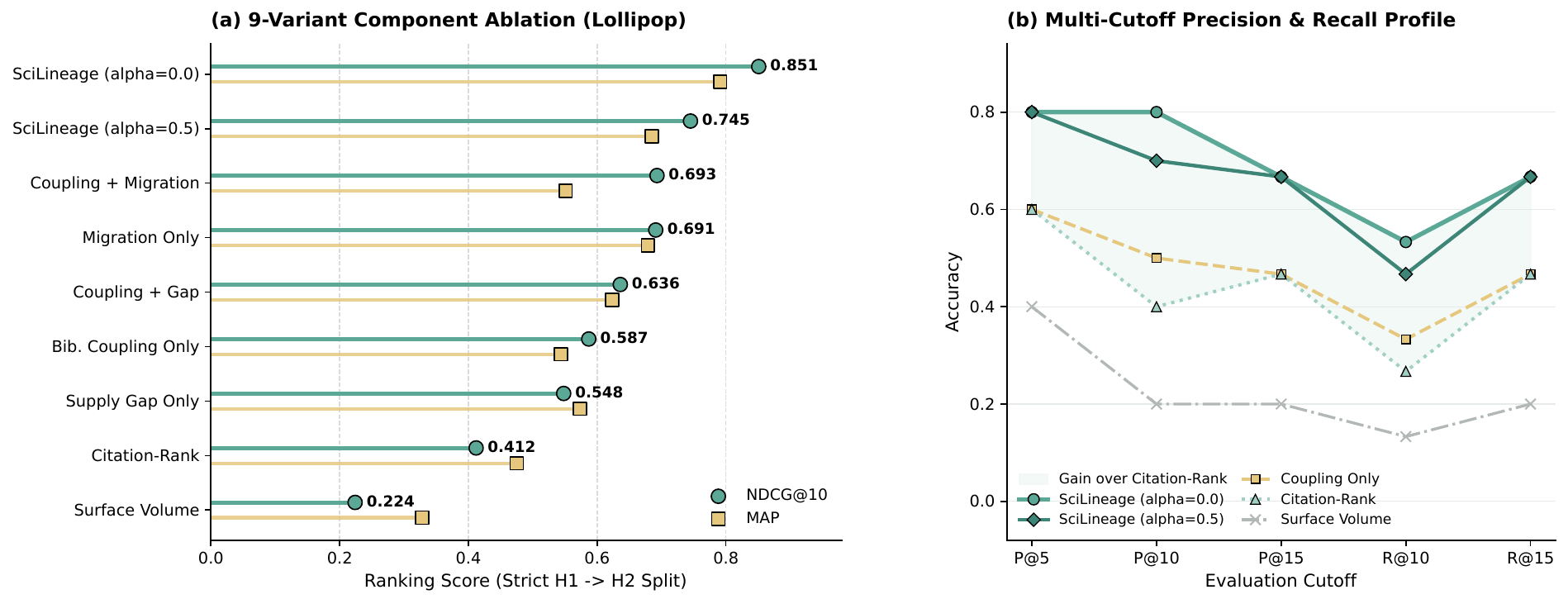}
\caption{\textbf{Structural white space prediction ablation and multi-cutoff precision--recall curves.} \textbf{(a)} Ordered 9-variant component ablation comparing surface volume, citation ranking, individual structural signals, and combined \textsc{SciLineage} predictors on NDCG@10. \textbf{(b)} Multi-cutoff precision and recall profiles from P@5 through R@15 across predictors.}
\label{fig:whitespace_ablation}
\end{figure}

\paragraph{Structural Survey White Space Prediction and Ablation.}
These findings explain why citation and volume heuristics miss emerging synthesis needs. To test whether structural signals overcome this limitation, nine predictor variants are evaluated on the H1 to H2 white space split (Table~\ref{tab:scene2_whitespace}, Figure~\ref{fig:macro_landscape}(c)--(d), and Figure~\ref{fig:whitespace_ablation}). Raw publication volume performs worst at 0.224 NDCG@10 because it prioritizes mature, heavily surveyed domains such as Topic Modeling even as their output contracts. Citation ranking improves to 0.412 NDCG@10 yet remains backward looking. Isolating each structural signal shows steady gains from survey supply gap through bibliographic coupling to researcher migration, confirming that author movement across domains is the strongest single leading indicator. Combining these signals in \sys{} raises NDCG@10 to 0.745 in the balanced setting and 0.851 in the migration-focused setting, maintaining a clear margin over citation ranking across the entire weighting range. On shorter quarterly windows, \sys{} leads on Q1 to Q2 and Q2 to Q3, whereas higher variance in Q3 to Q4 indicates that six-month horizons better match researcher migration timescales.

\begin{table*}[t]
\centering
\caption{\textbf{9-Variant Component Ablation on H1$\to$H2 Structural Survey White Space Prediction (12,000 linked works) and Rolling Quarterly Temporal Generalization.} Every predictor uses prior window signals only. Best value per column in \textbf{bold}, second best \underline{underlined}.}
\label{tab:scene2_whitespace}
\footnotesize
\resizebox{\textwidth}{!}{%
\begin{tabular}{@{}lcccccccc@{}}
\toprule
\textbf{Predictor Variant (H1 Signals Only)} & \textbf{P@5 $\uparrow$} & \textbf{P@10 $\uparrow$} & \textbf{P@15 $\uparrow$} & \textbf{R@10 $\uparrow$} & \textbf{R@15 $\uparrow$} & \textbf{MAP $\uparrow$} & \textbf{MRR $\uparrow$} & \textbf{NDCG@10 $\uparrow$} \\
\midrule
Surface Volume (Raw H1 Count) & 0.400 & 0.200 & 0.200 & 0.133 & 0.200 & 0.328 & \underline{0.500} & 0.224 \\
Citation-Rank (Mean H1 Citations) & \underline{0.600} & 0.400 & 0.467 & 0.267 & 0.467 & 0.475 & \underline{0.500} & 0.412 \\
Supply Gap Only ($\mathrm{Gap}_{H_1}$) & \underline{0.600} & 0.600 & 0.533 & 0.400 & 0.533 & 0.573 & \underline{0.500} & 0.548 \\
Bibliographic Coupling Only ($\mathrm{Bridge}_{H_1}$) & \underline{0.600} & 0.500 & 0.467 & 0.333 & 0.467 & 0.544 & \textbf{1.000} & 0.587 \\
Researcher Migration Only ($\mathrm{Mig}_{H_1}$) & \textbf{0.800} & 0.600 & \underline{0.600} & 0.400 & \underline{0.600} & 0.679 & \textbf{1.000} & 0.691 \\
Coupling + Migration (No Supply Gap) & \underline{0.600} & \underline{0.700} & 0.467 & \underline{0.467} & 0.467 & 0.551 & \textbf{1.000} & 0.693 \\
Coupling + Supply Gap ($\alpha = 1.0$) & \underline{0.600} & 0.600 & \underline{0.600} & 0.400 & \underline{0.600} & 0.623 & \textbf{1.000} & 0.636 \\
\textbf{\sys{} Balanced ($\alpha = 0.5$, Ours)} & \textbf{0.800} & \underline{0.700} & \textbf{0.667} & \underline{0.467} & \textbf{0.667} & \underline{0.685} & \textbf{1.000} & \underline{0.745} \\
\textbf{\sys{} Migration-Focused ($\alpha = 0.0$, Ours)} & \textbf{0.800} & \textbf{0.800} & \textbf{0.667} & \textbf{0.533} & \textbf{0.667} & \textbf{0.791} & \textbf{1.000} & \textbf{0.851} \\
\midrule
\textbf{Rolling Quarterly Generalization (NDCG@10)} & \multicolumn{2}{c}{\textbf{Surface Vol.}} & \multicolumn{2}{c}{\textbf{Citation-Rank}} & \multicolumn{2}{c}{\textbf{Coupling Only}} & \multicolumn{2}{c}{\textbf{\sys{} (Ours, $\alpha{=}0.5$)}} \\
\midrule
Q1 $\to$ Q2 ($n{=}29$ topics) & \multicolumn{2}{c}{0.394} & \multicolumn{2}{c}{0.449} & \multicolumn{2}{c}{\textbf{0.738}} & \multicolumn{2}{c}{\underline{0.540}} \\
Q2 $\to$ Q3 ($n{=}28$ topics) & \multicolumn{2}{c}{0.239} & \multicolumn{2}{c}{0.253} & \multicolumn{2}{c}{\underline{0.287}} & \multicolumn{2}{c}{\textbf{0.714}} \\
Q3 $\to$ Q4 ($n{=}29$ topics) & \multicolumn{2}{c}{0.217} & \multicolumn{2}{c}{\textbf{0.623}} & \multicolumn{2}{c}{\underline{0.384}} & \multicolumn{2}{c}{0.236} \\
\bottomrule
\end{tabular}%
}
\end{table*}

\begin{figure}[t]
\centering
\includegraphics[width=\textwidth]{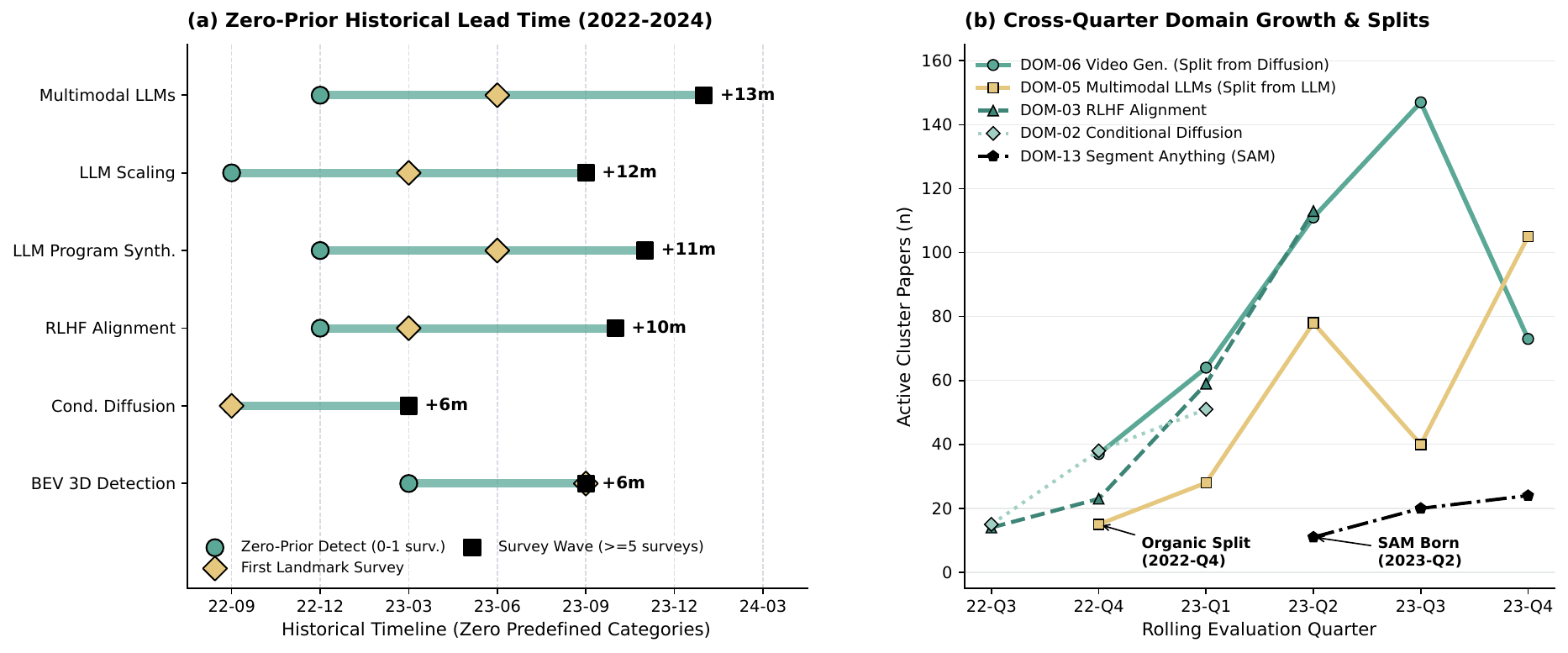}
\caption{\textbf{Historical emergence backtest and quarterly domain lifecycle trajectories (2022--2023 arXiv CS/AI).} \textbf{(a)} Lead time of bibliographic clustering weighted by recency relative to subsequent survey waves across six major AI paradigms without predefined categories. \textbf{(b)} Quarterly shared reference Jaccard tracking linking persistent lineages and capturing domain splits.}
\label{fig:historical_backtest}
\end{figure}

\begin{figure}[t]
\centering
\includegraphics[width=\textwidth]{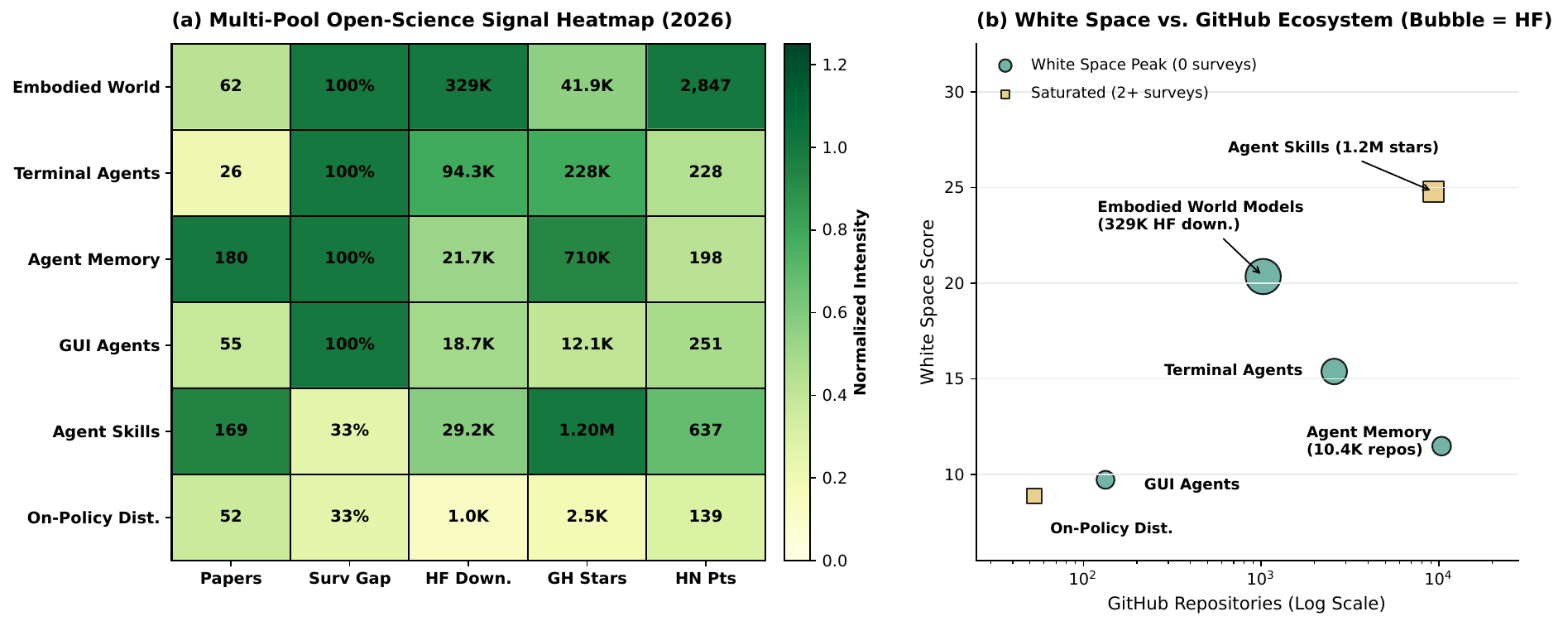}
\caption{\textbf{Multiple source open scientific signal fusion across six 2026 emergent AI survey domains.} \textbf{(a)} Normalized heatmap combining citation cluster scale, survey deficit, HuggingFace downloads, GitHub stars, and HackerNews discussions. \textbf{(b)} Comparison of repository scale against structural white space score separating developer and academic surges.}
\label{fig:multipool_2026}
\end{figure}

\paragraph{Unconstrained Historical Backtest and Live Discovery.}
While the H1 to H2 benchmark evaluates ranking over fixed disciplinary categories, long-horizon deployment requires discovering domains that have no prior labels. Accordingly, bibliographic clustering, community partitioning, quarterly lifecycle tracking, and domain naming are evaluated on both the 2021--2023 archive and the 2025--2026 stream. As shown in Figure~\ref{fig:historical_backtest} and Table~\ref{tab:openworld_backtest}, six landmark paradigms, namely LLM Scaling, Conditional Diffusion, RLHF Alignment, LLM Program Synthesis, BEV 3D Object Detection, and Multimodal LLMs, are discovered and named 6 to 13 months ahead of their survey waves, while domain splits such as Multimodal LLMs diverging from LLM Scaling are tracked across quarters. On the 2025--2026 stream fused with HuggingFace, GitHub, and HackerNews signals in Figure~\ref{fig:multipool_2026}, the same procedure identifies active unsurveyed white spaces including Embodied World Models for Policy Learning, Terminal Agents, LLM Agent Memory, and GUI Agents.

\begin{table*}[t]
\centering
\caption{\textbf{Unconstrained discovery across two eras (2022--2023 historical backtest and 2025--2026 live fusion).} Top block, historical detection quarter, existing survey count at detection, and lead time ahead of the survey wave. Bottom block, 2026 emergent domains paired with HuggingFace, GitHub, and HackerNews signals.}
\label{tab:openworld_backtest}
\footnotesize
\resizebox{\textwidth}{!}{%
\begin{tabular}{@{}llrrrrr@{}}
\toprule
\textbf{Historical Domain} & \textbf{Synthesized Survey Title} & \textbf{Detect} & \textbf{Surv $\le t$} & \textbf{Wave} & \textbf{Lead (1st)} & \textbf{Lead (Wave)} \\
\midrule
H1 & LLM Scaling, Capabilities, and Prompting & 2022-Q3 & 0 & 2023-09 & +6m & +12m \\
H2 & Conditional Diffusion for Image Generation & 2022-Q3 & 1 & 2023-03 & +0m & +6m \\
H3 & Aligning LLMs with Human Feedback & 2022-Q4 & 0 & 2023-10 & +3m & +10m \\
H4 & Large Language Models for Program Synthesis & 2022-Q4 & 0 & 2023-11 & +6m & +11m \\
H5 & Multimodal LLMs (Split from H1) & 2022-Q4 & 0 & 2024-01 & +6m & +13m \\
H6 & BEV Representations for 3D Object Detection & 2023-Q1 & 0 & 2023-09 & +6m & +6m \\
\midrule
\textbf{2026 Live Emergent Domain} & \textbf{Lifecycle Phase (Surv $\le t$)} & \textbf{WS Score} & \textbf{HF Down.} & \textbf{GH Repos} & \textbf{GH Stars} & \textbf{HN Pts} \\
\midrule
Embodied World Models & White Space Peak (0) & 20.35 & 329,336 & 1,026 & 41,907 & 2,847 \\
Terminal \& Coding Agents & White Space Peak (0) & 15.38 & 94,308 & 2,576 & 228,182 & 228 \\
LLM Agent Memory & White Space Peak (0) & 11.48 & 21,718 & 10,362 & 709,720 & 198 \\
GUI \& Mobile Agents & White Space Peak (0) & 9.72 & 18,739 & 133 & 12,076 & 251 \\
Agent Skills \& Tooling & Saturated (2) & 24.78 & 29,166 & 9,344 & 1,196,149 & 637 \\
On-Policy Distillation & Saturated (2) & 8.89 & 1,040 & 53 & 2,520 & 139 \\
\bottomrule
\end{tabular}%
}
\end{table*}

\paragraph{Bottom-Up Discovery of Fine Grained Domains.}
To further bridge broad disciplinary categories and narrower subfields within the contemporary graph, bibliographic community detection is applied directly to shared discriminative references in the 12,000-paper citation graph, yielding 45 fine grained domains matched to existing surveys. As summarized in Table~\ref{tab:finegrained_domains}, rapidly accelerating and sparsely surveyed areas such as World Action and Robot Policies, Recursive Self-Improvement, and Agentic Reinforcement are surfaced directly from citation structure. On these narrower domains, raw publication volume drops to 0.066 NDCG@10 and citation ranking reaches 0.212, whereas bibliographic coupling achieves 0.491 NDCG@10 and researcher migration achieves the highest MAP at 0.450.

\begin{table*}[t]
\centering
\caption{\textbf{Bottom-up fine grained emergent AI survey domains discovered from the 12,000-paper bibliographic coupling graph (45 communities) and H1$\to$H2 white space ranking.} Best predictor per column in \textbf{bold}, second best \underline{underlined}.}
\label{tab:finegrained_domains}
\footnotesize
\resizebox{\textwidth}{!}{%
\begin{tabular}{@{}llrrrrr@{}}
\toprule
\textbf{ID} & \textbf{Emergent Fine Grained AI Domain} & \textbf{H1$\to$H2 Growth} & \textbf{Exist.\ Surv.} & \textbf{Bridging} & \textbf{Migration} & \textbf{Struct.\ Score} \\
\midrule
F1 & World Action / Robot Policies & +305.1\% & 2 & 1.000 & 0.459 & 0.3648 \\
F2 & LLM Agents / Recursive Self-Improvement & +63.8\% & 2 & 0.986 & 0.495 & 0.3701 \\
F3 & LLM Agents / Agentic Reinforcement & +35.7\% & 3 & 1.000 & 0.887 & 0.4063 \\
F4 & Pathology Foundation / World Modeling & +38.0\% & 7 & 0.987 & 0.531 & 0.2395 \\
F5 & LLM Agents / Speculative Decoding & $-7.9\%$ & 0 & 1.000 & 0.556 & 0.7778 \\
F6 & LLM Reasoning / On-Policy Distillation & $-60.8\%$ & 3 & 0.992 & 0.469 & 0.3146 \\
\midrule
\textbf{Fine Grained Predictor (45 Domains)} & \textbf{P@5 $\uparrow$} & \textbf{P@10 $\uparrow$} & \textbf{R@10 $\uparrow$} & \textbf{MAP $\uparrow$} & \textbf{NDCG@10 $\uparrow$} & \\
\midrule
Surface Volume (Raw H1 Count) & 0.000 & 0.100 & 0.067 & 0.206 & 0.066 & \\
Citation-Rank (Mean H1 Citations) & 0.200 & 0.200 & 0.133 & 0.335 & 0.212 & \\
Bibliographic Coupling Only & \textbf{0.600} & \textbf{0.400} & \textbf{0.267} & \underline{0.425} & \textbf{0.491} & \\
Researcher Migration Only & \underline{0.400} & \underline{0.300} & \underline{0.200} & \textbf{0.450} & \underline{0.400} & \\
\textbf{\sys{} Composite ($\alpha = 0.5$, Ours)} & \underline{0.400} & \underline{0.300} & \underline{0.200} & 0.393 & 0.253 & \\
\bottomrule
\end{tabular}%
}
\end{table*}

\subsection{Continual Genealogy Evolution on Recent Frontier Streams}

\begin{figure}[t]
\centering
\includegraphics[width=\textwidth]{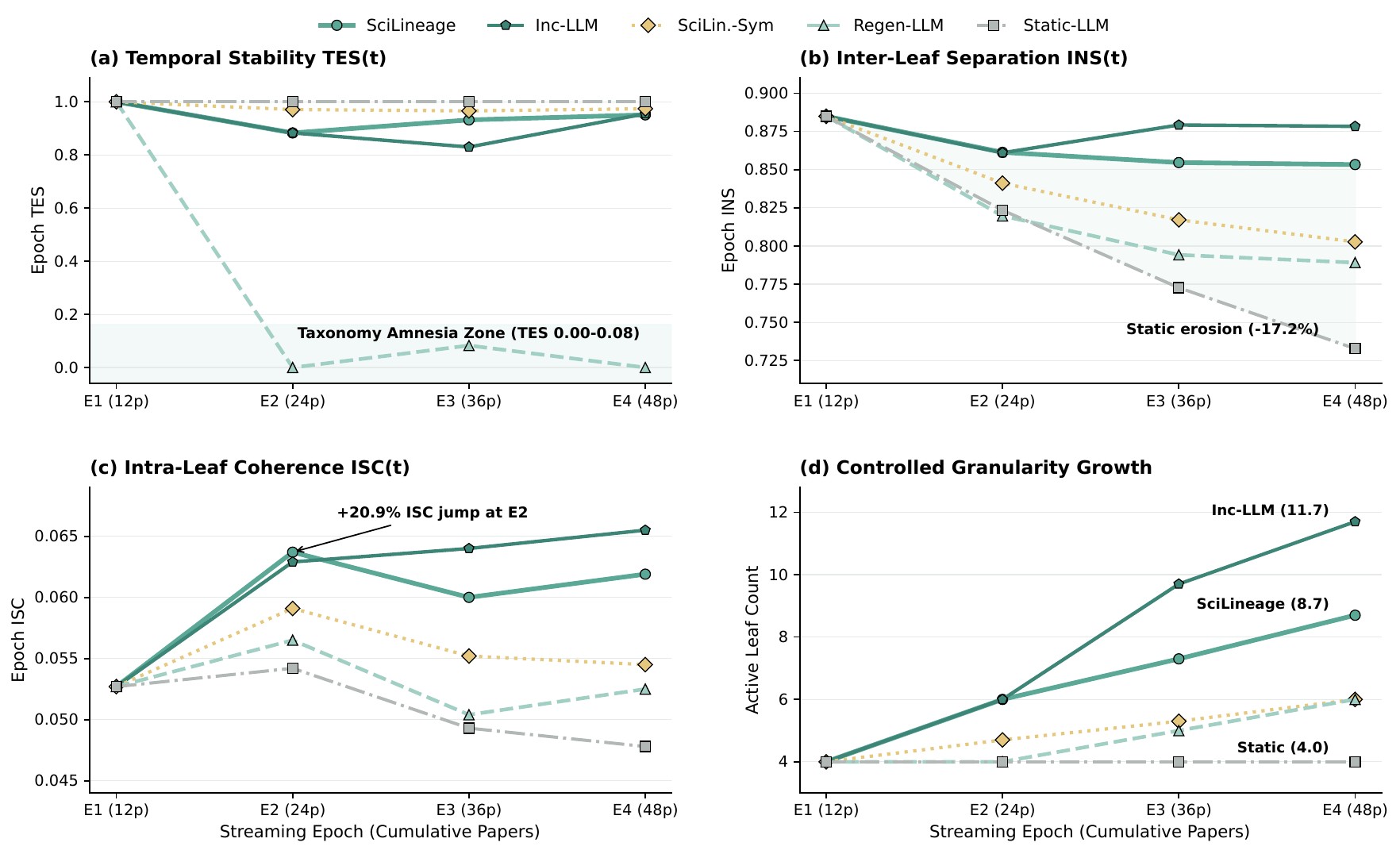}
\caption{\textbf{Sequential epoch continual genealogy trajectories across five regimes (Epoch 1 to Epoch 4).} \textbf{(a)} Temporal Edit Stability (\tes{}) comparing taxonomy amnesia under full regeneration against stabilization under \textsc{SciLineage}. \textbf{(b)} Inter-Leaf Separation (\ins{}) across epochs. \textbf{(c)} Intra-Leaf Semantic Coherence (\isc{}) following localized splitting. \textbf{(d)} Controlled leaf granularity growth across epochs.}
\label{fig:dynamic_trajectories}
\end{figure}

\begin{figure}[t]
\centering
\includegraphics[width=\textwidth]{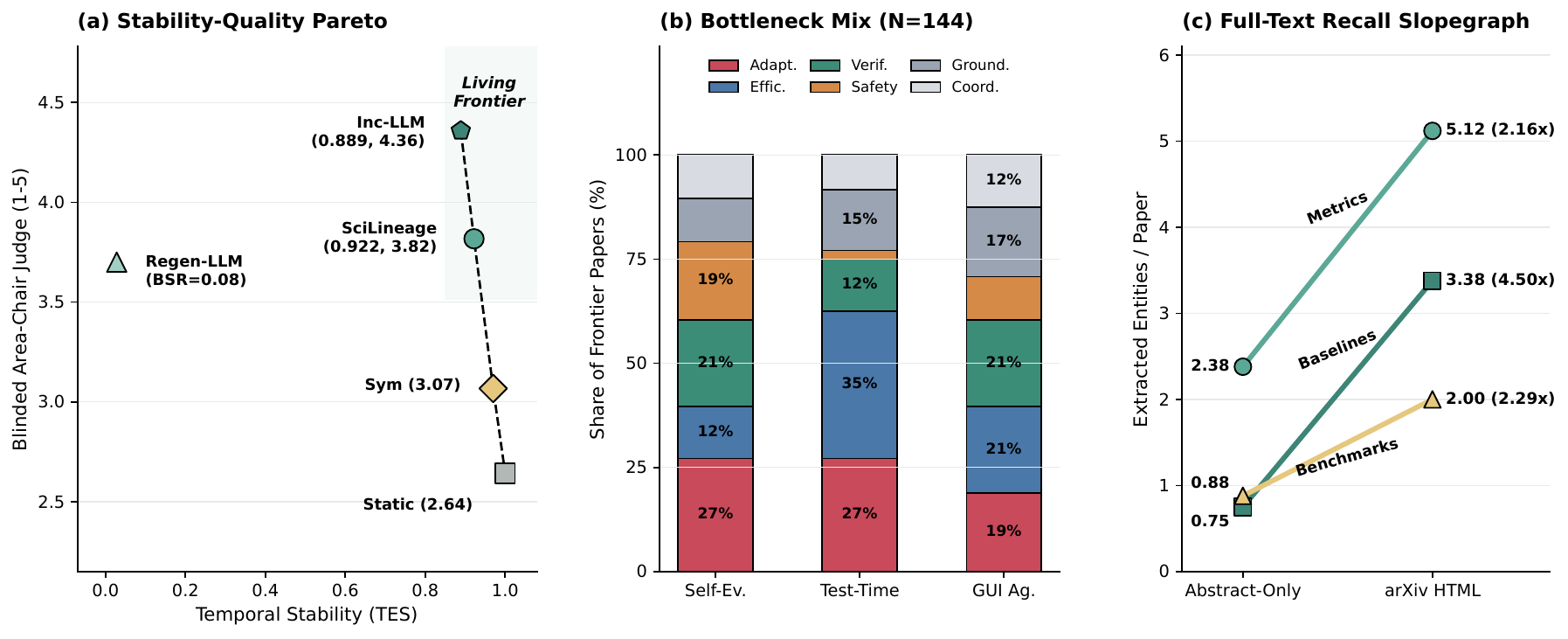}
\caption{\textbf{Continual genealogy Pareto frontier, epistemic bottleneck composition, and full manuscript extraction comparison.} \textbf{(a)} Stability--quality Pareto frontier across the five regimes on the 144-paper benchmark. \textbf{(b)} Stacked epistemic bottleneck composition across the three frontier domains. \textbf{(c)} Paired slopegraph comparing abstract versus full manuscript extraction across benchmarks, baselines, and evaluation metrics.}
\label{fig:postcutoff_bench}
\end{figure}

Having established how Layer I surfaces emerging domains, we next evaluate Layer II on unseen frontier streams to test whether gated bifurcation and retroactive lifting preserve taxonomic continuity without sacrificing synthesis quality. Table~\ref{tab:postcutoff_main}, Figure~\ref{fig:postcutoff_bench}, and Figure~\ref{fig:dynamic_trajectories} report final-epoch metrics and sequential epoch trajectories on the 144-paper recent benchmark across Self-Evolving Agents, Test-Time Scaling, and GUI Agents. Figure~\ref{fig:dynamic_trajectories} highlights the temporal dynamics missed by static snapshots. Across four epochs, Static-LLM steadily loses inter-leaf separation, Regen-LLM experiences taxonomy amnesia at every update, and \sys{} absorbs localized Epoch 2 bifurcations before stabilizing across Epochs 3 and 4.

\begin{table*}[t]
\centering
\caption{\textbf{Per-frontier and aggregate continual genealogy benchmark across three recent frontiers ($N = 144$ papers).} Structural stability and coherence metrics (\tes{}, \bsr{}, \isc{}, \ins{}, final leaf count) alongside blinded Area Chair judge scores (1--5). Best per block in \textbf{bold}, second best \underline{underlined}.}
\label{tab:postcutoff_main}
\footnotesize
\resizebox{\textwidth}{!}{%
\setlength{\tabcolsep}{4.0pt}
\begin{tabular}{@{}llcccccccccc@{}}
\toprule
\textbf{Frontier} & \textbf{Regime} & \textbf{\tes{} $\uparrow$} & \textbf{\bsr{} $\uparrow$} & \textbf{\isc{} $\uparrow$} & \textbf{\ins{} $\uparrow$} & \textbf{Leaves} & \textbf{Cov.} & \textbf{Orth.} & \textbf{Gran.} & \textbf{Util.} & \textbf{Judge $\uparrow$} \\
\midrule
\multirow{5}{*}{\textit{Self-Evolving}}
 & \texttt{Static-LLM} & \textbf{1.000} & \textbf{1.000} & 0.051 & 0.710 & 4 & 3.10 & 3.50 & 2.00 & 2.50 & 2.775 \\
 & \texttt{Regen-LLM} & 0.000 & 0.000 & 0.057 & 0.769 & 6 & 4.00 & \textbf{4.40} & 3.50 & \underline{4.00} & \underline{3.975} \\
 & \texttt{SciLineage-Sym} & \underline{0.945} & \textbf{1.000} & \underline{0.067} & \underline{0.837} & 8 & 4.10 & 3.70 & 3.10 & 3.60 & 3.625 \\
 & \textbf{\sys{} (Ours)} & 0.932 & \textbf{1.000} & 0.061 & 0.824 & 8 & \underline{4.20} & 3.60 & \underline{3.60} & 3.80 & 3.800 \\
 & \texttt{Inc-LLM} & 0.888 & \textbf{1.000} & \textbf{0.068} & \textbf{0.860} & 11 & \textbf{4.70} & \underline{4.10} & \textbf{4.60} & \textbf{4.40} & \textbf{4.450} \\
\midrule
\multirow{5}{*}{\textit{Test-Time}}
 & \texttt{Static-LLM} & \textbf{1.000} & \textbf{1.000} & 0.040 & 0.751 & 4 & 2.60 & 3.00 & 1.80 & 2.10 & 2.375 \\
 & \texttt{Regen-LLM} & 0.000 & 0.000 & \underline{0.046} & 0.820 & 6 & 3.70 & 2.90 & 3.20 & 3.10 & 3.225 \\
 & \texttt{SciLineage-Sym} & \underline{0.966} & \textbf{1.000} & 0.044 & 0.834 & 6 & 3.10 & 3.20 & 2.30 & 2.60 & 2.800 \\
 & \textbf{\sys{} (Ours)} & 0.916 & \textbf{1.000} & \textbf{0.061} & \underline{0.899} & 10 & \underline{3.90} & \underline{3.80} & \underline{3.50} & \underline{3.70} & \underline{3.725} \\
 & \texttt{Inc-LLM} & 0.887 & \textbf{1.000} & \textbf{0.061} & \textbf{0.903} & 12 & \textbf{4.50} & \textbf{4.10} & \textbf{4.40} & \textbf{4.40} & \textbf{4.350} \\
\midrule
\multirow{5}{*}{\textit{GUI Agents}}
 & \texttt{Static-LLM} & \textbf{1.000} & \textbf{1.000} & 0.052 & 0.737 & 4 & 3.20 & 3.20 & 2.10 & 2.60 & 2.775 \\
 & \texttt{Regen-LLM} & 0.083 & 0.250 & 0.054 & 0.778 & 6 & \underline{4.10} & 3.80 & \underline{3.80} & 3.90 & 3.900 \\
 & \texttt{SciLineage-Sym} & \textbf{1.000} & \textbf{1.000} & 0.052 & 0.737 & 4 & 3.20 & 3.20 & 2.10 & 2.60 & 2.775 \\
 & \textbf{\sys{} (Ours)} & \underline{0.919} & \textbf{1.000} & \underline{0.064} & \underline{0.837} & 8 & \underline{4.10} & \underline{3.90} & 3.70 & \underline{4.00} & \underline{3.925} \\
 & \texttt{Inc-LLM} & 0.893 & \textbf{1.000} & \textbf{0.067} & \textbf{0.872} & 12 & \textbf{4.50} & \textbf{4.20} & \textbf{4.00} & \textbf{4.40} & \textbf{4.275} \\
\midrule
\multirow{5}{*}{\textbf{3-Frontier Mean}}
 & \texttt{Static-LLM} & \textbf{1.000} & \textbf{1.000} & 0.048 & 0.733 & 4.0 & 2.97 & 3.23 & 1.97 & 2.40 & 2.642 \\
 & \texttt{Regen-LLM} & 0.028 & 0.083 & 0.052 & 0.789 & 6.0 & 3.93 & 3.70 & 3.50 & 3.67 & 3.700 \\
 & \texttt{SciLineage-Sym} & \underline{0.970} & \textbf{1.000} & 0.054 & 0.803 & 6.0 & 3.47 & 3.37 & 2.50 & 2.93 & 3.067 \\
 & \textbf{\sys{} (Ours)} & 0.922 & \textbf{1.000} & \underline{0.062} & \underline{0.853} & 8.7 & \underline{4.07} & \underline{3.77} & \underline{3.60} & \underline{3.83} & \underline{3.817} \\
 & \texttt{Inc-LLM} & 0.889 & \textbf{1.000} & \textbf{0.065} & \textbf{0.878} & 11.7 & \textbf{4.57} & \textbf{4.13} & \textbf{4.33} & \textbf{4.40} & \textbf{4.358} \\
\bottomrule
\end{tabular}%
}
\end{table*}

Three findings emerge from Table~\ref{tab:postcutoff_main}. First, full regeneration under Regen-LLM collapses temporal stability to 0.028 \tes{} and 0.083 \bsr{}, erasing nearly all branch identifiers across epochs and trailing \sys{} on blinded judge quality because flat rewrites lose hierarchical depth. Second, freezing categories under Static-LLM maintains stability at the cost of lower overall judge quality (2.642) as undivided clusters grow coarse. Third, \sys{} achieves the strongest stability--quality balance at 0.922 \tes{}, 1.000 \bsr{}, and a 3.817 judge score, substantially ahead of both Static-LLM and symbolic-only SciLineage-Sym. Unconstrained Inc-LLM attains a higher raw judge score of 4.358 by splitting more aggressively, at the expense of lower temporal stability and no stability gate protection against off topic noise.

\begin{figure}[!t]
\centering
\includegraphics[width=\textwidth,height=0.68\textheight,keepaspectratio]{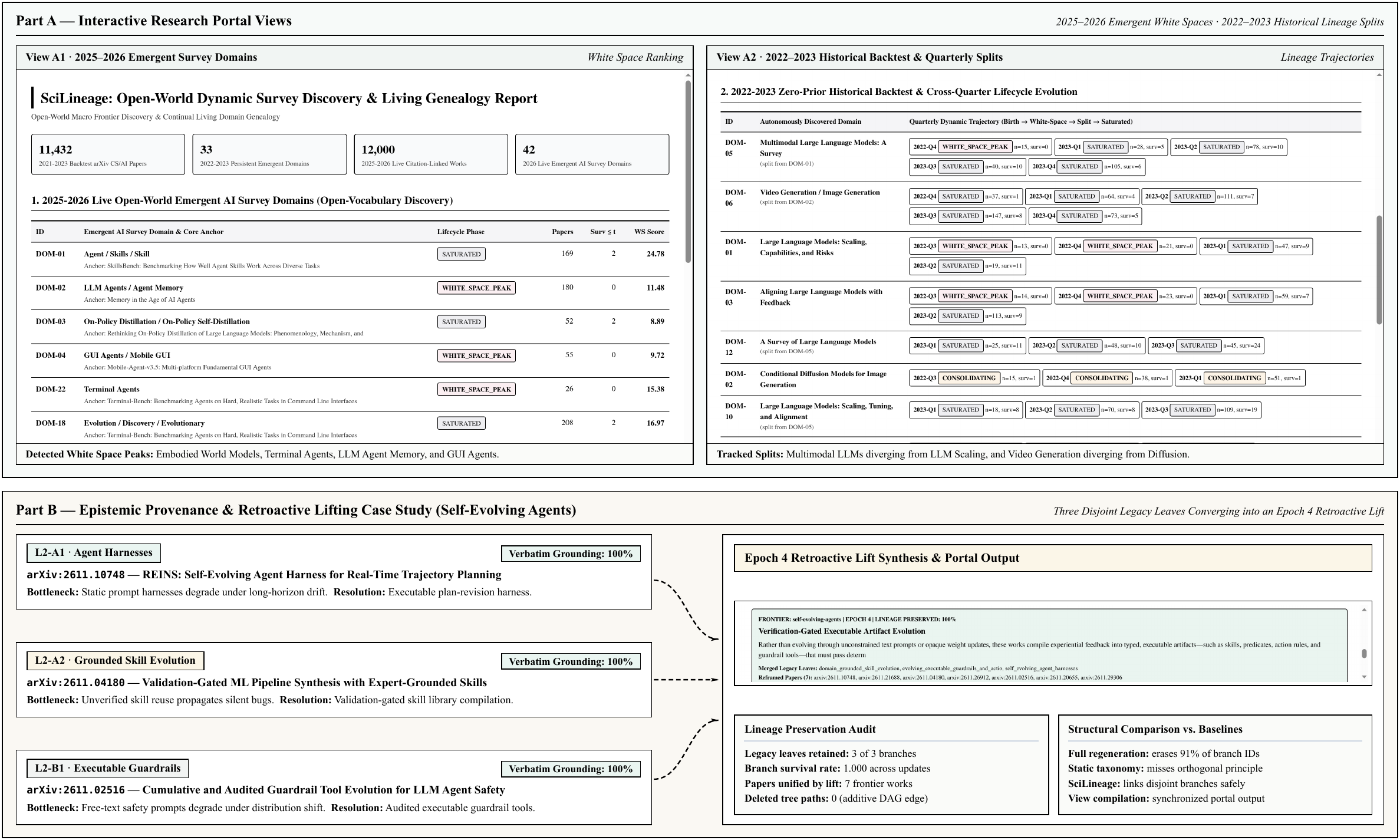}
\caption{\textbf{Complete case study and interactive research portal views.} \textbf{Part A}, rendered portal views presenting 2025--2026 unsurveyed white space peaks alongside 2022--2023 historical quarterly lineage splits. \textbf{Part B}, epistemic provenance trace on Self-Evolving Agents across three disjoint legacy leaves converging into an Epoch 4 retroactive synthesis card while preserving prior lineage paths.}
\label{fig:genealogy_trace}
\end{figure}

\paragraph{Retroactive Lifting.}
Across the 144 recent papers, \sys{} synthesizes six retroactive lifts reframing 28 papers across disjoint legacy leaves while preserving every historical lineage path in accordance with Proposition~\ref{prop:lineage}. Figure~\ref{fig:genealogy_trace} traces a representative lift on Self-Evolving Agents.

\subsection{Long-Horizon Replay, Adversarial Stress, and Systems Ablations}

To verify that these gains hold over longer horizons and under noisy arrival streams, Figure~\ref{fig:postcutoff_bench}(c) and Tables~\ref{tab:replay_12m}--\ref{tab:systems_ablation} evaluate 12-month continual replays, sensitivity to the churn penalty $\lambda$, adversarial off topic noise resistance, and systems ablations on provenance, multiple view compilation, and full manuscript ingestion.

\begin{table*}[t]
\centering
\caption{\textbf{12-Month continual replay, stability gate $\lambda$ phase-transition sweep, and adversarial hype stress test.} Results compare Static, Regen, and \sys{} across three 12-month frontier streams ($N = 892$ streamed papers), sensitivity to the churn penalty $\lambda$, and robustness under injected off topic noise.}
\label{tab:replay_12m}
\footnotesize
\resizebox{\textwidth}{!}{%
\begin{tabular}{@{}lcccccc@{}}
\toprule
\textbf{Frontier (12 Monthly Epochs)} & \textbf{Static \isc{}} & \textbf{Regen \isc{} (\tes{})} & \textbf{\sys{} \isc{}} & \textbf{\isc{} Gain} & \textbf{\sys{} \tes{}} & \textbf{Accepted / Prop.} \\
\midrule
Test-Time Scaling ($n{=}300$) & 0.0540 & \textbf{0.0768} (0.000) & \underline{0.0741} & +37.2\% & \textbf{0.9625} & 2 / 12 \\
Self-Evolving Agents ($n{=}292$) & 0.0579 & \underline{0.0774} (0.000) & \textbf{0.0795} & +37.3\% & \textbf{0.9623} & 3 / 13 \\
Multimodal \& World ($n{=}300$) & 0.0618 & \underline{0.0802} (0.000) & \textbf{0.0879} & +42.2\% & \textbf{0.9636} & 5 / 31 \\
\midrule
\textbf{Stability Gate $\lambda$ Sweep (Multimodal)} & \textbf{$\lambda{=}0.0$--$0.35$} & \textbf{$\lambda{=}0.50$} & \textbf{$\lambda{=}0.75$--$1.0$} & \multicolumn{3}{l}{\textbf{Phase Transition Behavior}} \\
\midrule
\sys{} \isc{} / \tes{} / Splits & 0.0751 / 0.972 / 2/27 & 0.0699 / 0.982 / 1/29 & 0.0635 / 1.000 / 0/29 & \multicolumn{3}{l}{Monotonic stability and granularity control via $\lambda$} \\
\midrule
\textbf{Adversarial Hype Stress} & \textbf{Noise 0\%} & \textbf{Noise 20\%} & \textbf{Noise 40\%} & \multicolumn{3}{l}{\textbf{Observation}} \\
\midrule
\sys{} \tes{} (Gated) & 0.9627 & 0.9677 & 0.9585 & \multicolumn{3}{l}{Rejects 17/20, 28/30, and 26/30 noisy splits} \\
\bottomrule
\end{tabular}%
}
\end{table*}

\begin{table*}[t]
\centering
\caption{\textbf{Provenance grounding, four view compilation, and full manuscript ingestion ablations.} All runtime, token, and recall metrics are measured end to end.}
\label{tab:systems_ablation}
\footnotesize
\resizebox{\textwidth}{!}{%
\begin{tabular}{@{}llrrrr@{}}
\toprule
\textbf{Ablation} & \textbf{Condition} & \multicolumn{4}{c}{\textbf{Measured Outcomes}} \\
\midrule
\multirow{2}{*}{\textbf{Provenance ($24$ papers, $72$ claims)}}
 & Unconstrained LLM & \multicolumn{2}{r}{Verified Claims 2 / 72} & \multicolumn{2}{r}{PGR 2.8\%} \\
 & \textbf{\sys{} Verbatim Ledger (Ours)} & \multicolumn{2}{r}{Verified Claims \textbf{72 / 72}} & \multicolumn{2}{r}{\textbf{PGR 100.0\%}} \\
\midrule
\multirow{2}{*}{\textbf{Complete Four View Compilation ($48$ papers)}}
 & Full LLM (4 calls) & Wall 85.23s & Prompt 27,740 tok & Calls 4 & Judge \textbf{4.63} \\
 & \textbf{\sys{} Compiler (Ours, 1 call)} & \textbf{16.24s (5.25$\times$)} & \textbf{206 tok ($-99.3\%$)} & \textbf{1 ($-75\%$)} & 3.10 \\
\midrule
\multirow{2}{*}{\textbf{Full Manuscript versus Abstract ($N = 8$)}}
 & Abstract Extraction & Bench/p 0.88 & Base/p 0.75 & Metrics/p 2.38 & Total 32 \\
 & \textbf{Full Manuscript} & \textbf{2.00 (2.29$\times$)} & \textbf{3.38 (4.50$\times$)} & \textbf{5.12 (2.16$\times$)} & \textbf{84} \\
\bottomrule
\end{tabular}%
}
\end{table*}

\paragraph{Provenance, Compilation Amortization, and Full Manuscript Recall.}
Table~\ref{tab:systems_ablation} highlights three systems findings. Unconstrained LLM extraction achieves only 2.8\% verbatim provenance grounding because models routinely paraphrase metrics and conflate claims, whereas deterministic substring verification raises grounding to 100.0\%. In complete four view compilation, \sys{} achieves a 5.25$\times$ elapsed speedup and a 99.3\% prompt-token reduction relative to full LLM generation, while the blinded judge rates deterministic structural projection lower in narrative fluency, indicating that pairing deterministic structural views with optional LLM narrative polishing provides the best balance. Finally, abstract extraction misses more than half of benchmarks and evaluation metrics and over three quarters of compared baselines, confirming the value of full manuscript table ingestion.

\section{Dynamic Case Studies and Failure Analysis}
\label{sec:qualitative}

Beyond aggregate metrics, qualitative analysis clarifies how both layers behave on concrete scientific streams. Table~\ref{tab:showcase_e2e} summarizes a four-epoch study on Self-Evolving Agents alongside verified provenance records. Rather than rebuilding the hierarchy at every update, the framework expands selectively during rapid paper influx, stabilizes once core subparadigms are established, and rejects noisy split proposals in later epochs while linking orthogonal methods across branches through \rlift{}. Every extracted claim remains grounded in a verbatim span from its source manuscript.

\begin{table*}[t]
\centering
\caption{\textbf{Complete dynamic showcase on Self-Evolving Agents (Nov--Dec 2026 arXiv stream).} Top block, sequential epoch streaming transitions and stability gate decisions. Bottom block, verbatim provenance entries verified against source manuscripts (PGR = 100.0\%).}
\label{tab:showcase_e2e}
\footnotesize
\resizebox{\textwidth}{!}{%
\begin{tabular}{@{}lrrrrrrl@{}}
\toprule
\textbf{Epoch} & \textbf{Papers} & \textbf{Leaves} & \textbf{Depth} & \textbf{\tes{}} & \textbf{\isc{}} & \textbf{\ins{}} & \textbf{Structural Transition} \\
\midrule
Epoch 1 & 12 & 4 & 1 & 1.000 & 0.0530 & 0.8695 & Seed L1 pillars initialized (12/12 accepted) \\
Epoch 2 & 24 & 8 & 2 & 0.796 & 0.0776 & 0.8938 & Local split accepted (+46.4\% ISC jump) \\
Epoch 3 & 36 & 8 & 2 & 1.000 & 0.0683 & 0.8538 & Stable routing (12/12 assignments) \\
Epoch 4 & 48 & 8 & 2 & 1.000 & 0.0615 & 0.8241 & 3 noisy splits rejected, retroactive lift links 7 papers \\
\midrule
\textbf{Paper ID} & \multicolumn{3}{l}{\textbf{Extracted Mechanism (View 2)}} & \multicolumn{3}{l}{\textbf{Verified Verbatim Source Span (PGR = 100\%)}} & \textbf{Status} \\
\midrule
\texttt{2611.01834} & \multicolumn{3}{l}{Modular atom recombination (intent, rule, data, server)} & \multicolumn{3}{l}{``built from scratch for specific tasks, failing to generalize''} & Verified \\
\texttt{2611.02516} & \multicolumn{3}{l}{Executable, audited guardrail tool evolution} & \multicolumn{3}{l}{``rely on fixed rules, prompts, or classifiers that generalize poorly''} & Verified \\
\texttt{2611.04180} & \multicolumn{3}{l}{Structural, execution, and semantic validation gates} & \multicolumn{3}{l}{``rigid templates, target narrow domains, or generate unreliable''} & Verified \\
\bottomrule
\end{tabular}%
}
\end{table*}

\paragraph{Case Study 1. Why Structural White Spaces Outperform Surface Volume.}
Examining the top predictions on the H1 to H2 benchmark explains why structural signals outperform volume heuristics (the full top-10 ranking appears in Appendix~\ref{app:whitespaces}). Rapidly accelerating, sparsely surveyed intersections such as Law, AI, and Intellectual Property and Psychiatry, Mental Health, and Neuroscience are ranked first due to strong bridging across communities, substantial researcher migration, and low survey coverage. In contrast, surface volume and citation ranking place Topic Modeling first, even though it already contains 477 published surveys and contracted in output during H2. Ecosystem activity reinforces this distinction. Early-stage Multimodal and World Models exhibit much higher dataset than model downloads, signaling infrastructure formation before consolidation, whereas mature Agentic RAG is dominated by model downloads.

\paragraph{Case Study 2. Retroactive Lifting Without Amnesia.}
In Self-Evolving Agents (Figure~\ref{fig:genealogy_trace}), papers on adaptive harnesses, grounded skill libraries, and executable safety guardrails initially landed in three separate L2 leaves. By Epoch 4, \rlift{} identified a shared resolution principle across these disjoint branches, namely verification-gated executable artifact evolution, and linked seven papers under a secondary DAG node while keeping every legacy tree path intact. Analogous retroactive lifts emerged in Test-Time Scaling and GUI Agents (complete catalog in Appendix~\ref{app:lifts}).

\paragraph{Failure Mode Analysis.}
In addition to these strengths, blinded area chair critiques point to three failure modes. First, conservative stability gating left one 15-paper search and guidance cluster unsplit in Test-Time Scaling that Inc-LLM subdivided further, accounting for most of the judge gap between the two regimes. Second, hybrid papers bridging memory and harness design fit two sibling leaves simultaneously, suggesting that soft multi-label routing could complement retroactive lifting. Third, fixed-length identifier generation truncated two long L2 branch names, reducing readability scores.

\section{Limitations, Ethical Considerations, and Conclusion}
\label{sec:conclusion}

\paragraph{Limitations.}
Three limitations remain for future work. First, coarse disciplinary labels in bibliometric databases aggregate narrower subproblems, so tighter coupling between citation clustering and full manuscript epistemic signals is a natural extension. Second, structured full manuscript sources are widely available for recent preprints yet remain incomplete for older archival papers, where alternative document table extraction is needed. Third, the blinded area chair evaluation relies on a single frontier LLM judge, and multi-judge panels with human expert calibration would further strengthen external validity.

\paragraph{Ethical and Open Scientific Considerations.}
All experiments rely on public scholarly repositories and open-source metadata streams. By grounding extracted claims in verbatim source spans and auditing survey coverage decay, \sys{} aims to discourage ungrounded automated review generation and direct synthesis effort toward sparsely surveyed scientific frontiers.

\paragraph{Conclusion.}
\sys{} has been presented as a meta-level survey synthesis framework operating above individual static reviews. By combining unconstrained macro frontier discovery with a living domain genealogy and amortized compilation of synchronized views, automated literature synthesis is shifted from static text generation toward continuous, auditable scientific infrastructure.

\bibliographystyle{plainnat}
\bibliography{refs}

\clearpage
\appendix

\section{Proofs of Formal Propositions}
\label{app:proofs}

\begin{proof}[Proof of Proposition~\ref{prop:stability}]
By construction of Algorithm~\ref{alg:scilineage}, \bif{} never deletes, renames, or reassigns the parent of any existing node $v \in V_{t-1}^{\text{tree}}$. Instead, it appends child nodes $\{v_1, v_2\}$ beneath $v$ when Eq.~\eqref{eq:churn_gate} holds. Therefore $V_{t-1}^{\text{tree}} \subseteq V_t^{\text{tree}}$, which directly implies $\bsr(\mathcal{G}_{t-1}, \mathcal{G}_t) = |V_{t-1}^{\text{tree}} \cap V_t^{\text{tree}}| / |V_{t-1}^{\text{tree}}| = 1.0$. For any paper $p \in \mathcal{P}_{\le t-1}$ assigned to leaf $v$, if $v$ is not split, its leaf remains $v$. If $v$ is split into $\{v_1, v_2\}$, $v$ remains on $p$'s root to leaf path, so ancestor preserving lineage continuity is $1.0$. Under strict exact leaf matching, at most $k \cdot m_{\max}$ previously assigned papers move from parent $v$ to a direct child, giving $\tes \ge 1 - \frac{k \cdot m_{\max}}{|\mathcal{P}_{\le t-1}|}$.
\end{proof}

\begin{proof}[Proof of Proposition~\ref{prop:lineage}]
The \rlift{} operator operates exclusively on the auxiliary node set $V_t^{\text{lift}}$ and edge set $E_t^{\text{lift}}$, leaving $(V_t^{\text{tree}}, E_t^{\text{tree}})$ and the primary leaf mapping $\phi_t$ unmodified. Hence for every paper $p \in P(u)$, its tree path $\pi(p)$ from root to $\phi_t(p)$ is identical before and after \rlift{}, incurring zero tree edit distance while adding $|P(u)|$ retroactive semantic links.
\end{proof}

\begin{proof}[Proof of Proposition~\ref{prop:amortization}]
Generating $V$ independent survey views from scratch requires passing $N$ paper records into each view's LLM context, yielding $\Theta(V \cdot N \cdot \bar{\ell})$ prompt tokens (where $\bar{\ell}$ is mean record length) and $V$ LLM calls. In \sys{}, $V-1$ structured views are deterministic linear projections over $\mathcal{G}_t$ and $\mathcal{L}_t$ requiring zero LLM tokens, while the single narrative view conditions on $|V_t^{\text{leaf}}| + |V_t^{\text{lift}}|$ compressed node summaries, yielding $\mathcal{O}(|V_t^{\text{leaf}}| + |V_t^{\text{lift}}|)$ prompt tokens and a compression ratio scaling as $\mathcal{O}\big(\frac{V \cdot N}{|V_t^{\text{leaf}}|}\big)$.
\end{proof}

\section{Catalog of Recent Retroactive Lifts and Epistemic Triples}
\label{app:lifts}

Table~\ref{tab:app_lifts} lists representative epistemic triples and \rlift{} abstractions extracted on our 144-paper Nov--Dec 2026 arXiv benchmark.

\begin{table*}[h]
\centering
\caption{\textbf{Representative recent epistemic triples and \rlift{} abstractions.} Every paper retains 100\% of its original legacy tree path.}
\label{tab:app_lifts}
\footnotesize
\begin{tabularx}{\textwidth}{@{}p{2.3cm}p{3.4cm}p{4.3cm}X@{}}
\toprule
\textbf{Paper / Lift} & \textbf{Inherited Assumption} & \textbf{Diagnosed Bottleneck} & \textbf{Resolution Mechanism / Unifying Principle} \\
\midrule
\texttt{2611.01834} (LegoEnv) & Task environments are generated independently from scratch. & Prevents reusing shared components and propagating bug fixes. & Composes environments from reusable atoms (intent, rule, data, server) evolved on feedback. \\
\texttt{2611.02516} (Guardrails) & Static rules, prompts, or classifiers secure LLM agents. & Static guardrails fail on emerging unconstrained safety risks. & Externalizes security into audited, executable guardrail tools evolved through interaction. \\
\texttt{2611.03868} (EvoGroup) & Individual-user manual memory suffices for group collaboration. & Fails to capture shared group knowledge and dynamic contexts. & Confidence-gated trajectory selection with progressive uncertainty reflection. \\
\midrule
\textbf{Lift \#1} (Self-Ev., 7 papers) & \multicolumn{3}{p{12.8cm}}{\textbf{Verification-Gated Executable Artifact Evolution.} Unifies Harnesses (\texttt{2611.10748}, \texttt{2611.21688}), Skills (\texttt{2611.04180}, \texttt{2611.26912}), and Guardrails (\texttt{2611.02516}, \texttt{2611.20655}, \texttt{2611.29306}) around compiling experiential feedback into deterministically verified executable artifacts.} \\
\textbf{Lift \#2} (Self-Ev., 5 papers) & \multicolumn{3}{p{12.8cm}}{\textbf{Causal Failure Attribution for Targeted Evolution.} Replaces blind outcome-only trial-and-error with localized causal failure diagnosis across capability repair, skill coverage, and adversarial robustness.} \\
\bottomrule
\end{tabularx}
\end{table*}

\section{Top Predicted Structural White Spaces and HuggingFace Ecosystem Signals}
\label{app:whitespaces}

Table~\ref{tab:app_ws} reports the top-ranked candidate topics from the H1$\to$H2 white space benchmark alongside their H1 structural features and realized H2 growth, while Table~\ref{tab:app_hf} summarizes the HuggingFace Hub model and dataset download signals across six AI frontiers.

\begin{table*}[h]
\centering
\caption{\textbf{Top Predicted Survey White Spaces versus Saturated Legacy Baseline.} \sys{} surfaces rapidly accelerating, sparsely surveyed interdisciplinary intersections while demoting shrinking saturated topics.}
\label{tab:app_ws}
\footnotesize
\resizebox{\textwidth}{!}{%
\begin{tabular}{@{}lrrrrrr@{}}
\toprule
\textbf{Candidate Topic (OpenAlex)} & \textbf{H1 Papers} & \textbf{H2 Papers} & \textbf{Exist.\ Surv.} & \textbf{Bridging} & \textbf{Migration} & \textbf{Realized $y_{\text{WS}}$} \\
\midrule
Psychiatry, Mental Health, Neuroscience & 273 & 372 & 4 & 0.396 & 0.333 & +0.209 \\
Law, AI, and Intellectual Property & 254 & 342 & 1 & 0.247 & 0.183 & +0.290 \\
AI-based Problem Solving and Planning & 876 & 1,184 & 40 & 0.706 & 0.201 & +0.107 \\
Evolutionary Algorithms and Applications & 291 & 455 & 14 & 0.517 & 0.210 & +0.166 \\
Logic, Reasoning, and Knowledge & 389 & 553 & 12 & 0.402 & 0.288 & +0.166 \\
\midrule
\textit{Baseline \#1, Topic Modeling (Saturated)} & 7,446 & 6,884 & 477 & 0.559 & 0.158 & $-0.018$ \\
\bottomrule
\end{tabular}%
}
\end{table*}

\begin{table}[h]
\centering
\caption{\textbf{HuggingFace Hub ecosystem signals across six AI frontiers.} Model and dataset download ratios distinguish pre-consolidation infrastructure bursts from mature model-heavy domains.}
\label{tab:app_hf}
\footnotesize
\begin{tabular}{@{}lrrrr@{}}
\toprule
\textbf{AI Frontier} & \textbf{Model Downloads} & \textbf{Model Likes} & \textbf{Dataset Downloads} & \textbf{Model/Dataset Ratio} \\
\midrule
Self-Evolving Agents & 7,498,212 & 4,622 & 2,475,239 & 3.03$\times$ \\
Agentic RAG & 6,980,793 & 3,016 & 291,179 & 23.97$\times$ \\
Test-Time Scaling \& Reasoning & 4,481,137 & 8,206 & 584,777 & 7.66$\times$ \\
AI Safety \& Alignment & 520,961 & 409 & 237,877 & 2.19$\times$ \\
GUI \& Computer-Use Agents & 277,972 & 551 & 443,309 & 0.63$\times$ \\
Multimodal \& World Models & 12,616 & 84 & 324,376 & 0.04$\times$ \\
\bottomrule
\end{tabular}
\end{table}

\section{Blinded Area Chair Rubric and Reproducibility Protocol}
\label{app:rubric}

All 15 final taxonomies from the recent benchmark were anonymized (mapping regimes to blinded labels A through E per frontier) and evaluated by a blinded frontier LLM judge on four 1 to 5 Likert criteria. Coverage assesses whether the taxonomy captures all major emerging subparadigms in the 48-paper cohort, Orthogonality evaluates whether sibling branches are conceptually mutually exclusive without redundant overlap, Granularity measures whether leaf sizes remain balanced without overly coarse clusters or single-paper fragmentation, and Survey Utility judges whether an area chair would accept the hierarchy as the structural backbone of a major venue survey. All data processing pipelines, benchmark corpora, evolved genealogies, blinded evaluation outputs, and verification utilities are released in the repository for reproducibility.

\end{document}